\documentclass{article}
\usepackage{arxiv}

\usepackage{changes}

\usepackage{tikz}
\usetikzlibrary{arrows.meta,positioning,calc,decorations.pathreplacing}

\usepackage[numbers]{natbib}
\usepackage{amsmath}
\usepackage{amssymb}
\usepackage{amsthm}
\usepackage{mathtools}
\usepackage{xcolor}
\usepackage[
    colorlinks=true,
    linkcolor=green,
    citecolor=blue,
    urlcolor=blue,
    filecolor=green,
    breaklinks=true ]{hyperref}

\newcommand{\TV}{\mathsf{TV}}
\newcommand{\sE}{\mathsf{E}}
\newcommand{\sK}{\mathsf{K}}

\DeclareMathOperator{\Law}{Law}

\newtheorem{definition}{Definition}
\newtheorem{theorem}{Theorem}
\newtheorem{lemma}{Lemma}
\newtheorem{proposition}{Proposition}
\newtheorem{corollary}{Corollary}

\author{
  Alireza Daeijavad \\
  Department of Computing and Software\\
  McMaster University \\
  \texttt{daeijava@mcmaster.ca} \\
  \And
  Shahab Asoodeh\\
  Department of Computing and Software\\
  McMaster University\\
  \texttt{asoodeh@mcmaster.ca}
}
\title{Exponentially Sharp Mixing Bounds for Non-Convex Projected Langevin Monte Carlo}
\date{}
\begin{document}
\maketitle

\begin{abstract} 
We study the mixing time of projected Langevin Monte Carlo (P-LMC) for smooth, non-convex potentials on compact convex domains. We establish a mixing-time bound in total variation distance of $O(\sqrt{\Lambda}e^{\Lambda/8}\log\Lambda)$, for fixed \(c:=1+\eta M>1\), where \(M\) is the gradient Lipschitz constant, \(\eta\) is the step size, and \(\Lambda\) is a parameter governed by \(M\), $\eta$, and the domain diameter. We also construct a one-dimensional concave quadratic potential with mixing time $\Omega(\sqrt{\Lambda}e^{\Lambda/8})$, showing that the exponential dependence is optimal up to a logarithmic factor. For non-convex potentials, we relax prior structural assumptions and allow nonempty batches drawn i.i.d.\ from any distribution, independently of the Gaussian noise. Our multi-step analysis achieves the sharp exponential dependence \(e^{\Lambda/8}\) in the non-convex setting and recovers the optimal mixing-time bound for convex potentials as a special case. Our main technical tool is a multi-step strong data processing inequality for the hockey-stick divergence, obtained by optimally distributing Gaussian shifts along the Langevin trajectory. The hockey-stick representation extends our analysis to other $f$-divergences with finite Gaussian-shift profiles at \(\sqrt{1+\Lambda}\), yielding KL, \(\chi^2\), and Rényi mixing bounds.
\end{abstract}

\section{Introduction}

Langevin Monte Carlo (LMC) is a fundamental algorithm for sampling from a target distribution $\pi\propto e^{-u}$. Given a step size $\eta>0$, LMC is obtained by discretizing the Langevin diffusion, resulting in a discrete-time Markov chain whose stationary distribution, denoted by $\pi^\eta$, can be viewed as a step-size-dependent approximation of $\pi$.  Each iteration combines a gradient-based update with Gaussian noise.

A fundamental question is how quickly the chain forgets its initialization and converges to $\pi^\eta$. For smooth (i.e., with Lipschitz-continuous gradient) convex potential $u$ on a bounded domain, Altschuler and Talwar~\cite{altschuler2022resolving} showed that \textit{projected} LMC (P-LMC) mixes in total variation (TV) in order $\frac{D^2}{\eta}$ iterations at constant accuracy, where $D$ is the diameter of the projection set. More precisely, they showed $T_{\mathrm{mix},\mathsf{TV}}(\frac{1}{4})\asymp \frac{D^2}{\eta}$.
Their analysis brought ``privacy amplification by iteration'' (PABI)~\cite{feldman2018privacy}, a technique developed for privacy analysis of iterative stochastic algorithms such as SGD, into the sampling literature. The argument relies crucially on the non-expansiveness of gradient updates. Much less is known without convexity, when a single gradient step may expand distances.

We study the mixing of P-LMC when $u$ is smooth but not necessarily convex. In this setting, a single gradient step can be expansive, so the non-expansive argument underlying existing convex analyses no longer applies. Nevertheless, we show that the Gaussian noise accumulated over multiple iterations still induces a nontrivial contraction, which leads to explicit mixing-time bounds in TV and more general divergences.

More precisely, if $u$ is $M$-smooth, i.e.,
\(\|\nabla u(x)-\nabla u(y)\|\leq M\|x-y\|\)
for all \(x,y\) in the domain, then we show that the mixing time in TV grows exponentially in a parameter $\Lambda\coloneqq D^2\Big(M+\frac{\eta M^2}{2}\Big)$. In fact, for fixed \(c:=1+\eta M>1\), we prove the upper bound (stated informally)
$$T_{\mathrm{mix},\TV}(1/4)\lesssim\log\Lambda\,\sqrt{\Lambda}\,e^{\Lambda/8},$$
and complement it with a one-dimensional concave quadratic potential satisfying
$$T_{\mathrm{mix},\TV}(1/4)\gtrsim\sqrt{\Lambda}\,e^{\Lambda/8}.$$
Hence the exponential dependence on $\Lambda$ is unavoidable under smoothness alone, and our upper bound is sharp up to a logarithmic factor. To our knowledge, this is the first nearly matching upper and lower characterization of the mixing time of P-LMC in the smooth non-convex setting without additional assumptions. At the same time, our framework recovers the optimal convex mixing rate of Altschuler and Talwar~\cite{altschuler2022resolving} and yields geometric mixing under strong convexity.

Our analysis is built around the hockey-stick divergence (or $\sE_\gamma$-divergence), which reduces to TV when $\gamma=1$. A broad class of $f$-divergences admits an integral representation in terms of hockey-stick divergence \cite{sason2016fdivergence}, such as KL and $\chi^2$-divergences. Thus, controlling the $\sE_\gamma$-divergence of the P-LMC kernel allows us to obtain mixing bounds for several other divergences in a unified way. In particular, we show (stated informally)
$$T_{\mathrm{mix},\mathsf{KL}}(\varepsilon)\lesssim\log\Lambda\,\sqrt{\Lambda}\,e^{\Lambda/8}\Big(\log\Lambda+\log(1/\varepsilon)\Big),$$
and
$$T_{\mathrm{mix},\chi^2}(\varepsilon)\lesssim\log\Lambda\,\sqrt{\Lambda}\,e^{\Lambda/8}\Big(\Lambda+\log(1/\varepsilon)\Big).$$
Similarly, since R\'enyi divergence of order $\alpha$ is related to an $f$-divergence, the same argument gives for $\alpha>1$
$$T_{\mathrm{mix},D_\alpha}(\varepsilon)\lesssim\log\Lambda\,\sqrt{\Lambda}\,e^{\Lambda/8}\Big(\alpha^2\Lambda+\log(1/\varepsilon)\Big).$$
Hence, our hockey-stick analysis provides a common route to mixing bounds in TV, KL, $\chi^2$, R\'enyi divergence, and more general $f$-divergences.

Our main technical tool is an adaptive Gaussian-shift construction, related in spirit to PABI. Fix two initial states $x$ and $y$. In the non-convex setting, the deterministic gradient updates may be expansive, thus driving both trajectories with the same Gaussian increments need not bring them closer together. Instead, we adaptively shift the Gaussian increments of one trajectory so that the two paths coalesce after $k$ steps. We then show that the hockey-stick divergence between their endpoint distributions reduces to the divergence between the original and shifted noise paths. Because the shifts can depend on the past, the shifted path need not be jointly Gaussian. We can still bound the shifts’ total effect by the hockey-stick divergence between two shifted Gaussian distributions.

Finally, we extend our analysis to the stochastic mini-batch setting, where the potential has a finite-sum structure and each iteration uses a randomly selected batch of component functions. Unlike the preceding analysis, which treats all batches through the same worst-case bound, we allow different batches to have different behaviors. We show that geometric mixing can still occur even if some batch updates are expansive, provided the updates are contractive on average.

To keep the main body focused, we present the main proof ideas there and defer all proofs to Appendix~\ref{app:deferred-proofs}.

\paragraph{Related Work.}
Altschuler and Talwar~\cite{altschuler2022resolving} established the sharp mixing time of P-LMC for smooth convex potentials on bounded convex domains. For constant TV accuracy their upper and lower bounds are both of order $D^2/\eta$, and their analysis also yields mixing bounds for KL, $\chi^2$, Hellinger, and R\'enyi divergences, as well as geometric rates under strong convexity. Convexity enters through non-expansiveness of every gradient update. Our result recovers their convex rate from the same multi-step formula, but our main interest is the opposite regime in which individual updates may be expansive.

The closest work to ours is Bravo et al.~\cite{bravo2025mixing}, who extend PABI beyond non-expansive updates through a modulus-of-continuity analysis. Their general PABI bound applies in particular to $M$-smooth non-convex potentials with expansive gradient updates. Specializing this bound to our setting and converting the resulting KL control to TV yields a mixing-time dependence of order $e^{\Lambda/2}$, up to logarithmic factors. In contrast, our direct hockey-stick analysis gives the sharper dependence $e^{\Lambda/8}$, and our lower bound shows that this exponent is optimal.

Bravo et al.~\cite{bravo2025mixing} also derive a non-convex mixing theorem under the stronger assumptions of smoothness and strong dissipativity, while their stochastic mini-batch result is restricted to the convex setting. Our smooth non-convex result requires no dissipativity and applies directly to random mini-batches, including updates that may be individually expansive but contractive on average. Moreover, they do not provide a corresponding non-convex mixing lower bound.

In our previous work \cite{daeijavad2026local}, we derived mixing-time bounds for P-LMC by quantifying the contraction induced by a single iteration and repeatedly applying this estimate. A key limitation of this approach is that it fails to fully exploit the cumulative smoothing effect of Gaussian noise across iterations. In contrast, we analyze contraction over a block of iterations directly by optimally allocating adaptive Gaussian shifts across the block. This shift from a \textit{one-step} to a \textit{multi-step} perspective yields an exponentially sharper TV mixing-time upper bound, which we show to be tight up to a logarithmic factor.

Appendix~\ref{app:related-work} discusses additional related work and provides more detailed comparisons.

\paragraph{Notation.}
Random variables are denoted by uppercase letters, and $\Law(X)$ denotes the law of $X$. We use calligraphic letters for sets, except $\mathcal N$, which denotes a Gaussian distribution. The set of probability measures on a measurable space $\mathcal X$ is denoted by $\mathcal P(\mathcal X)$. A differentiable function $f:\mathbb R^d\to\mathbb R$ is $M$-smooth if its gradient is $M$-Lipschitz. If $\sK:\mathcal X\to\mathcal P(\mathcal Y)$ is a Markov kernel and $\mu\in\mathcal P(\mathcal X)$, then $\mu\sK\in\mathcal P(\mathcal Y)$ is defined by $\mu\sK(A)\coloneqq\int_{\mathcal X}\sK(x,A)\mu(dx)$. For a probability measure $\mu$ and a measurable map $T$, we write $T_{\#}\mu$ for the push-forward of $\mu$ by $T$. Throughout, $\|\cdot\|$ denotes the Euclidean norm and $I_d$ the $d\times d$ identity matrix. For $n\in\mathbb N$, let $[n]\coloneqq{\{1,\ldots,n\}}$. We write $(a)_+\coloneqq\max\{a,0\}$, $\log_+a\coloneqq\max\{\log a,0\}$, $a\wedge b\coloneqq\min\{a,b\}$, and $a\vee b\coloneqq\max\{a,b\}$. $a\lesssim_\alpha b$ means $a\le C_\alpha b$ for some $C_\alpha$ depending only on $\alpha$.

\section{Preliminaries}
\label{sec:preliminaries}
In this section, we collect the basic notions of contraction and mixing time used throughout the paper and introduce the P-LMC dynamics.

\subsection{Contraction coefficients and mixing time}
Let $f:(0,\infty)\to\mathbb R$ be convex with $f(1)=0$. For probability measures $\mu$ and $\nu$ with $\mu\ll\nu$, the $f$-divergence is $D_f(\mu\|\nu)\coloneqq\mathbb E_\nu[f(d\mu/d\nu)]$, with the usual extension when absolute continuity does not hold. The family includes KL-divergence, TV distance, and $\chi^2$-divergence and is closely related to R\'enyi divergence. Our analysis is  primarily based on the $\mathsf E_\gamma$-divergence. For $\gamma\ge1$,
\begin{equation}\label{eq:defE_gamma}
    \sE_\gamma(\mu\|\nu)\coloneqq\sup_{A\subseteq\mathcal X}[{\mu(A)-\gamma\nu(A)}],
\end{equation}
where the supremum is over measurable sets. If $\mu$ and $\nu$ have densities $p$ and $q$ with respect to a common dominating measure $\lambda$, then $\sE_\gamma(\mu\|\nu)=\int(p-\gamma q)_+d\lambda$. In particular, $\sE_1(\mu\|\nu)=\TV(\mu,\nu)$.
Like every $f$-divergence, $\mathsf E_\gamma$ satisfies the data processing inequality: for every Markov kernel $\sK$, $\sE_\gamma(\mu\sK\|\nu\sK)\le\sE_\gamma(\mu\|\nu).$
The associated contraction coefficient is
$$\eta_\gamma(\sK)\coloneqq\sup_{\substack{\mu,\nu\in\mathcal P(\mathcal X):\sE_\gamma(\mu\|\nu)>0}}\frac{\sE_\gamma(\mu\sK\|\nu\sK)}{\sE_\gamma(\mu\|\nu)}.$$
A useful property of $\mathsf E_\gamma$-divergence is that this optimization admits the two-point characterization \cite{asoodeh2020contraction,asoodeh2023privacy}
\begin{equation}\label{eq:twoPoint}
    \eta_\gamma(\sK)=\sup_{x,y\in\mathcal X}\sE_\gamma(\sK(x,\cdot)\|\sK(y,\cdot)).
\end{equation}

Let $\sK$ be the transition kernel of a time-homogeneous Markov chain with stationary distribution $\pi$. Let $\mu_k=\mu_0\sK^k$ where $\sK^k$ is the kernel corresponding to the $k$-step chain. 
For $\gamma\ge1$ and $\varepsilon\in(0,1)$, we define the $\mathsf E_\gamma$-mixing time \cite{Zamanlooy_MixingTime} by
\begin{equation*}
    T_{\mathrm{mix},\mathsf E_\gamma}(\varepsilon)\coloneqq\min\Big\{k:\sup_{\mu_0}\big[\sE_\gamma(\mu_k\|\pi)\vee\sE_\gamma(\pi\|\mu_k)\big]\le\varepsilon\Big\}.
\end{equation*}
At $\gamma=1$, this is the standard TV mixing time. The two-point characterization \eqref{eq:twoPoint} connects the multi-step contraction coefficient $\eta_\gamma(\sK^k)$ directly to mixing time. Indeed, for any initial distribution $\mu_0$, stationarity of $\pi$ and the definition of the contraction coefficient give
$$\sE_\gamma(\mu_0\sK^k\|\pi)\vee\sE_\gamma(\pi\|\mu_0\sK^k)\le\eta_\gamma(\sK^k),$$
where we used $\sE_\gamma(\mu\|\nu)\le1$ for probability measures. Hence, a bound such as $\sE_\gamma(\sK^k(x, \cdot)\|\sK^k(y, \cdot))\leq \varepsilon$ for all $x,y\in\mathcal X$ yields $T_{\mathrm{mix},\mathsf E_\gamma}(\varepsilon)\le k$.

A basic ingredient in our analysis is the exact $\mathsf E_\gamma$-divergence between Gaussian distributions with the same covariance. For $\gamma\ge1$ and $r>0$, define
$$\theta_\gamma(r)\coloneqq Q\Big(\frac{\log\gamma}{r}-\frac r2\Big)-\gamma Q\Big(\frac{\log\gamma}{r}+\frac r2\Big),$$
where $Q(t)\coloneqq(2\pi)^{-1/2}\int_t^\infty e^{-s^2/2}\,ds$, and set $\theta_\gamma(0)\coloneqq0$. Then, for every $m,m'\in\mathbb R^d$ and $\sigma>0$,
\begin{equation}\label{eq:GaussianShift}
    \sE_\gamma\big(\mathcal N(m,\sigma^2I_d)\big\|\mathcal N(m',\sigma^2I_d)\big)=\theta_\gamma\Big(\frac{\|m-m'\|}{\sigma}\Big).
\end{equation}
It then follows that $\theta_\gamma(r)$ is non-decreasing in $r$ and non-increasing in $\gamma$. Additional properties and several useful bounds for $\theta_\gamma$ are collected in Appendix~\ref{app:properties}.

\subsection{Projected Langevin Monte Carlo}
\label{sec:PLMC}
Let $\mathcal K\subset\mathbb R^d$ be compact and convex with diameter $D$, and $u_i:\mathcal K\to\mathbb R$, $i\in[n]$, be $M$-smooth. For a nonempty batch $B\subseteq[n]$, define the batch gradient map as
$$\psi_B(x)\coloneqq x-\frac{\eta}{|B|}\sum_{i\in B}\nabla u_i(x),$$
where $\eta>0$ is the step size.

\begin{definition}[Projected Langevin Monte Carlo]
\label{projectedLMC}
Let $\{B_k\}_{k}$ be an i.i.d.\ sequence of nonempty subsets of $[n]$, sampled from a fixed distribution and independently of an i.i.d.\ sequence $Z_k\sim\mathcal N(0,I_d)$. Projected Langevin Monte Carlo (P-LMC) is the Markov chain
$$X_{k+1}=\Pi_{\mathcal K}\big(\psi_{B_k}(X_k)+\sqrt{2\eta} Z_k\big),$$
where $\Pi_{\mathcal K}$ denotes Euclidean projection onto $\mathcal K$. We denote its one-step transition kernel by $\sK$ and its stationary distribution by $\pi^\eta$. Thus, $X_k\sim \mu_0\sK^k$ with the initial distribution $\mu_0$.
\end{definition}

The behavior of the deterministic maps $\psi_B$ plays a central role in the mixing analysis. It is known that if every $u_i$ is convex and $M$-smooth and $\eta\le 2/M$, then $\psi_B$ is non-expansive; see, e.g., \cite[Proposition~18]{feldman2018privacy}. More generally, under $M$-smoothness alone, $\psi_B$ is $(1+\eta M)$-Lipschitz; see, e.g., \cite[Lemma~3.6]{hardt2016train}. We recall these standard bounds in Appendix~\ref{app:batch-map-lipschitz}. To measure expansiveness of gradient maps, we define its modulus of continuity on $\mathcal K$ for a batch $B$ as 
$$\omega_B(r)\coloneqq\sup\{\|\psi_B(x)-\psi_B(y)\|:x,y\in\mathcal K,\ \|x-y\|\le r\}.$$
In particular, if $\psi_B$ is $c$-Lipschitz, then $\omega_B(r)\le cr$.

For a realized batch sequence $\mathbf B=(B_0,\ldots,B_{k-1})$, let $\sK_{\mathbf B}^k(x,\cdot)$ denote the law of $X_k$ conditional on $\mathbf B$ with $X_0=x$. We write $\sK^k(x,\cdot)$ for the unconditional $k$-step transition law, obtained by averaging over the random batch sequence. 

\section{Adaptive Gaussian Shifts}
\label{sec:adaptive-shifts}

We now develop a framework for bounding the multi-step contraction coefficient of the P-LMC transition kernel by adaptively shifting its Gaussian increments. Fix two initial states $x,y\in\mathcal K$. The idea is to modify the noise along the trajectory started from $y$ so that it coalesces with the trajectory started from $x$ after $k$ steps. Data processing then reduces the divergence between the two endpoint distributions to the divergence between the original and shifted Gaussian noise paths. We first construct shifts that force coalescence at time $k$, control the resulting change in the noise-path law, and finally optimize the shifts across the $k$ steps.

\subsection{Shifted noise path}
\label{sec:endpoint-representation}
Fix $x,y\in\mathcal K$ and a realized batch sequence $\mathbf B=(B_0,\ldots,B_{k-1})$. Let $\{X_t\}_{t=0}^k$ and $\{Y_t\}_{t=0}^k$ be the P-LMC trajectories started from $X_0=x$ and $Y_0=y$ and driven by the same Gaussian sequence $Z_0,\ldots,Z_{k-1}$. When the maps $\psi_{B_t}$ are expansive, this synchronous coupling need not reduce the distance between the two trajectories. We therefore introduce an auxiliary trajectory $\{\widetilde Y_t\}_{t=0}^k$, also started from $y$, whose Gaussian increments are shifted according to
$$\widetilde Y_{t+1}=\Pi_{\mathcal K}\big(\psi_{B_t}(\widetilde Y_t)+\sqrt{2\eta}\,Z_t+V_t\big),\qquad \widetilde Y_0=y,$$
where $V_t$ is measurable with respect to $\mathcal F_t\coloneqq\sigma(Z_0,\ldots,Z_{t-1})$. Thus, $V_t$ is determined before the fresh Gaussian increment $Z_t$ is observed.

Define $W\coloneqq(Z_0,\ldots,Z_{k-1})$ and $\widetilde W\coloneqq(\widetilde Z_0,\ldots,\widetilde Z_{k-1})$, where $\widetilde Z_t\coloneqq Z_t+V_t/\sqrt{2\eta}$. For a noise path $w=(w_0,\ldots,w_{k-1})\in(\mathbb R^d)^k$, let $F_{y,\mathbf B}(w)$ be the endpoint of the P-LMC recursion started from $y$ and driven by $w$, i.e., $F_{y,\mathbf B}(W)=Y_k$ and $F_{y,\mathbf B}(\widetilde W)=\widetilde Y_k$.
Let 
$$\mathbf P\coloneqq\Law(W)=\mathcal N(0,I_d)^{\otimes k}, \quad   \mathbf Q\coloneqq\Law(\widetilde W).$$
Since $Y_k\sim\sK_{\mathbf B}^k(y,\cdot)$, we have $(F_{y,\mathbf B})_\#\mathbf P=\sK_{\mathbf B}^k(y,\cdot)$. If the shifts satisfy $\widetilde Y_k=X_k$, then $(F_{y,\mathbf B})_\#\mathbf Q=\sK_{\mathbf B}^k(x,\cdot)$. Hence, by data processing,
\begin{equation}\label{eq:DPIConstruction} \sE_\gamma\big(\sK_{\mathbf B}^k(x,\cdot)\|\sK_{\mathbf B}^k(y,\cdot)\big)\le\sE_\gamma(\mathbf Q\|\mathbf P). \end{equation}
Thus, the endpoint comparison reduces to constructing shifts that force $\widetilde Y_k=X_k$ while keeping the divergence between $\mathbf Q$ and $\mathbf P$ small. In particular, bounding the $k$-step contraction coefficient $\eta_\gamma(\sK^k)$ reduces to bounding $\sE_\gamma(\mathbf Q\|\mathbf P)$. The tightest bound is obtained by the ``optimal'' noise shifts, discussed next.

\begin{figure}[t]
\centering
\begin{tikzpicture}[
    x=0.92cm,
    y=0.88cm,
    >=Latex,
    font=\small,
    refpath/.style={black,line width=1.15pt},
    syncpath/.style={gray!62,line width=1.05pt},
    shiftpath/.style={blue!72!black,line width=1.2pt},
    originalbadge/.style={
        circle,
        draw=black,
        fill=white,
        minimum size=6.2mm,
        inner sep=0pt,
        line width=.70pt
    },
    shiftedbadge/.style={
        circle,
        draw=blue!72!black,
        fill=white,
        minimum size=6.2mm,
        inner sep=0pt,
        line width=.70pt
    },
    calloutblack/.style={->,black,line width=.55pt},
    calloutblue/.style={->,blue!65!black,line width=.60pt},
    noiseguide/.style={
        densely dotted,
        gray!35,
        line width=.30pt
    },
    shiftarrow/.style={->,blue!70!black,line width=.65pt},
    panelarrow/.style={->,gray!55,line width=.9pt}
]

\coordinate (X0)  at (0.35,3.55);
\coordinate (X1)  at (1.95,3.94);
\coordinate (X2)  at (3.55,3.56);
\coordinate (XmL) at (4.80,3.88);
\coordinate (XmR) at (5.50,4.08);
\coordinate (Xk)  at (6.75,3.46);

\coordinate (Y0)  at (0.35,0.72);
\coordinate (Y1)  at (1.95,1.03);
\coordinate (Y2)  at (3.55,1.24);
\coordinate (YmL) at (4.80,0.8);
\coordinate (YmR) at (5.50,0.95);
\coordinate (Yk)  at (6.75,1.52);

\coordinate (S0)  at (0.35,0.72);
\coordinate (S1)  at (1.95,1.85);
\coordinate (S2)  at (3.55,1.80);
\coordinate (SmL) at (4.80,2.3);
\coordinate (SmR) at (5.50,2.60);
\coordinate (Sk)  at (6.75,3.46);

\coordinate (RX0) at ($(X0)!.50!(X1)$);
\coordinate (RX1) at ($(X1)!.50!(X2)$);
\coordinate (RX2) at ($(X2)!.50!(XmL)$);
\coordinate (RXk) at ($(XmR)!.50!(Xk)$);

\coordinate (RS0) at ($(S0)!.50!(S1)$);
\coordinate (RS1) at ($(S1)!.50!(S2)$);
\coordinate (RS2) at ($(S2)!.50!(SmL)$);
\coordinate (RSk) at ($(SmR)!.50!(Sk)$);


\coordinate (O0pos) at (1.15,2.95);
\coordinate (O1pos) at (2.75,4.45);
\coordinate (O2pos) at (4.35,4.45);
\coordinate (Okpos) at (5.95,4.45);

\coordinate (N0pos) at (1.15,1.95);
\coordinate (N1pos) at (2.75,2.60);
\coordinate (N2pos) at (4.35,2.80);
\coordinate (Nkpos) at (5.95,2.02);


\coordinate (LZ0) at (1.15,-1.82);
\coordinate (LZ1) at (2.75,-1.82);
\coordinate (LZ2) at (4.35,-1.82);
\coordinate (LZk) at (5.95,-1.82);

\coordinate (LT0) at (1.15,-2.95);
\coordinate (LT1) at (2.75,-2.95);
\coordinate (LT2) at (4.35,-2.95);
\coordinate (LTk) at (5.95,-2.95);


\draw[refpath]   (X0)--(X1)--(X2)--(XmL);
\draw[syncpath]  (Y0)--(Y1)--(Y2)--(YmL);
\draw[shiftpath] (S0)--(S1)--(S2)--(SmL);

\draw[refpath]   (XmR)--(Xk);
\draw[syncpath]  (YmR)--(Yk);
\draw[shiftpath] (SmR)--(Sk);

\node[font=\scriptsize] at ($(XmL)!.50!(XmR)$) {$\cdots$};

\node[gray!62,font=\scriptsize]
    at ($(YmL)!.50!(YmR)$)
    {$\cdots$};

\node[blue!72!black,font=\scriptsize]
    at ($(SmL)!.50!(SmR)$)
    {$\cdots$};

\foreach \p in {X0,X1,X2,XmL,XmR,Xk}
    \fill[black] (\p) circle (2.2pt);

\foreach \p in {Y0,Y1,Y2,YmL,YmR,Yk}
    \fill[gray!62] (\p) circle (2.2pt);

\foreach \p in {S0,S1,S2,SmL,SmR,Sk}
    \fill[blue!72!black] (\p) circle (2.2pt);


\node[font=\scriptsize,anchor=south]
    at ($(X0)+(0,0.05)$) {$X_0$};

\node[font=\scriptsize,anchor=south]
    at ($(X1)+(0,0.05)$) {$X_1$};

\node[font=\scriptsize,anchor=south]
    at ($(X2)+(0,0.05)$) {$X_2$};

\node[font=\scriptsize,anchor=south]
    at ($(Xk)+(0.02,0.1)$) {$X_k$};

\node[font=\scriptsize,anchor=north]
    at ($(Y0)+(0,-0.05)$) {$Y_0$};

\node[font=\scriptsize,anchor=north]
    at ($(Y1)+(0,-0.05)$) {$Y_1$};

\node[font=\scriptsize,anchor=north]
    at ($(Y2)+(0,-0.05)$) {$Y_2$};

\node[font=\scriptsize,anchor=north]
    at ($(Yk)+(0,-0.05)$) {$Y_k$};

\node[
    blue!72!black,
    font=\scriptsize,
    anchor=west
] at ($(S0)+(-0.70,0.55)$)
{$\widetilde Y_0=Y_0$};

\node[
    blue!72!black,
    font=\scriptsize,
    anchor=south
] at ($(S1)+(0,0.05)$)
{$\widetilde Y_1$};

\node[
    blue!72!black,
    font=\scriptsize,
    anchor=south
] at ($(S2)+(0,0.05)$)
{$\widetilde Y_2$};

\node[
    blue!72!black,
    font=\scriptsize,
    anchor=west
] at ($(Xk)+(-0.40,-0.50)$)
{$\widetilde Y_k=X_k$};

\draw[blue!72!black,line width=1pt] (Xk) circle (4.5pt);


\node[originalbadge] (O0) at (O0pos) {};
\node[originalbadge] (O1) at (O1pos) {};
\node[originalbadge] (O2) at (O2pos) {};
\node[originalbadge] (Ok) at (Okpos) {};

\node[font=\tiny] at (O0.center) {$Z_0$};
\node[font=\tiny] at (O1.center) {$Z_1$};
\node[font=\tiny] at (O2.center) {$Z_2$};
\node[font=\tiny] at (Ok.center) {$Z_{k-1}$};

\node[shiftedbadge] (N0) at (N0pos) {};
\node[shiftedbadge] (N1) at (N1pos) {};
\node[shiftedbadge] (N2) at (N2pos) {};
\node[shiftedbadge] (Nk) at (Nkpos) {};

\node[font=\tiny] at (N0.center) {$\widetilde Z_0$};
\node[font=\tiny] at (N1.center) {$\widetilde Z_1$};
\node[font=\tiny] at (N2.center) {$\widetilde Z_2$};
\node[font=\tiny] at (Nk.center) {$\widetilde Z_{k-1}$};


\draw[calloutblack]
    (O0.north east) to[out=30,in=310] (RX0);

\draw[calloutblack]
    (O1.south east) to[out=-30,in=40] (RX1);

\draw[calloutblack]
    (O2.south west) to[out=190,in=110] (RX2);

\draw[calloutblack]
    (Ok.south east) to[out=-40,in=50] (RXk);

\draw[calloutblue]
    (N0.south west) to[out=240,in=130] (RS0);

\draw[calloutblue]
    (N1.south west) to[out=210,in=130] (RS1);

\draw[calloutblue]
    (N2.south west) to[out=-110,in=110] (RS2);

\draw[calloutblue]
    (Nk.north east) to[out=50,in=315] (RSk);


\draw[->,black!50,line width=.5pt]
    (0.18,.10)--(7.02,.10);

\node[below,font=\scriptsize] at (0.35,.1) {$0$};
\node[below,font=\scriptsize] at (1.95,.1) {$1$};
\node[below,font=\scriptsize] at (3.45,.1) {$2$};
\node[below,font=\scriptsize] at (5.15,.1) {$\cdots$};
\node[below,font=\scriptsize] at (6.75,.1) {$k$};

\end{tikzpicture}

\caption{The trajectories $\{X_t\}$, $\{Y_t\}$, and $\{\widetilde Y_t\}$ together with the noise $Z_t$ and $\widetilde Z_t$ used at each iteration.} 
\label{fig:adaptive-shift}
\end{figure}
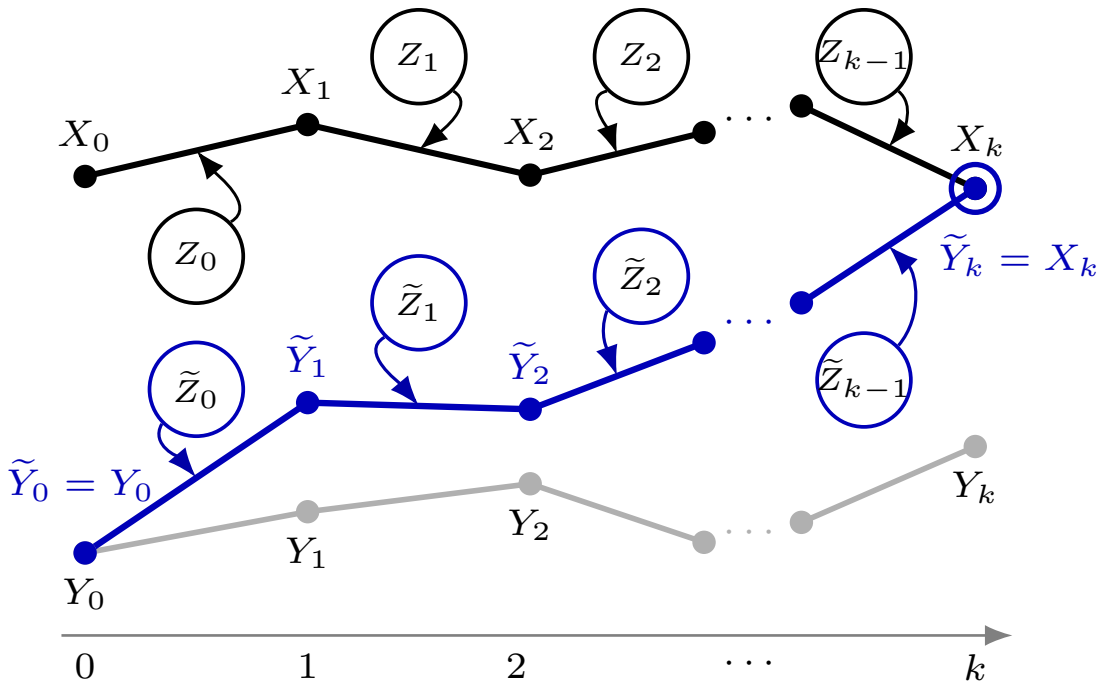

\subsection{Constructing the adaptive shifts}
\label{sec:constructing-shifts}
Let $r_0,\ldots,r_k$ be deterministic nonnegative numbers satisfying $r_0\ge\|x-y\|$ and $r_k=0$. We view $r_t$ as a prescribed upper bound on the distance between $X_t$ and $\widetilde Y_t$. Starting from $\|X_0-\widetilde Y_0\|\le r_0$, we choose $V_t$ recursively so that $\|X_t-\widetilde Y_t\|\le r_t$ implies $\|X_{t+1}-\widetilde Y_{t+1}\|\le r_{t+1}$. Since $r_k=0$, this guarantees $\widetilde Y_k=X_k$.

For \(t=0,\ldots,k-1\), let \(\Delta_t:=\psi_{B_t}(X_t)-\psi_{B_t}(\widetilde Y_t)\). The pre-projection difference is then \(\Delta_t-V_t\). We choose the smallest shift in the direction of $\Delta_t$ that reduces this difference to at most $r_{t+1}$. To do this, we set $V_t=0$ if $\Delta_t=0$, and otherwise,
$V_t\coloneqq\Big(1-\frac{r_{t+1}}{\|\Delta_t\|}\Big)_+\Delta_t$.
Then, $V_t$ is $\mathcal F_t$-measurable and it can be verified that $\|\Delta_t-V_t\|=\|\Delta_t\|\wedge r_{t+1}$ and $\|V_t\|=(\|\Delta_t\|-r_{t+1})_+.$ In particular, we obtain $\|X_{t+1}-\widetilde Y_{t+1}\|\leq r_{t+1}$. Thus, it follows by induction that $\|X_t-\widetilde Y_t\|\leq r_t$ for \textit{all} $t$. 

\begin{lemma}
\label{lem:pathwise-interpolation}
For the shifts defined above, \begin{align*}
\|X_t-\widetilde Y_t\| &\le r_t && (t=0,\ldots,k),\\
\|V_t\| &\le a_t && (t=0,\ldots,k-1),
\end{align*}  where \(a_t\coloneqq\bigl(\omega_{B_t}(r_t)-r_{t+1}\bigr)_+\). In particular, $\widetilde Y_k=X_k$.
\end{lemma}

This lemma gives a pathwise construction that forces the two trajectories to meet at time $k$, with each shift controlled by $a_t$; see Fig.~\ref{fig:adaptive-shift}. It remains to quantify the divergence between the shifted noise law $\mathbf Q$ and the original noise law $\mathbf P$.

\subsection{The cost of adaptive Gaussian shifts}
\label{sec:adaptive-gaussian-lemma}

If the shifts were deterministic, then $\mathbf P$ and $\mathbf Q$ would be Gaussian with the same covariance, and \eqref{eq:GaussianShift} would give their $\mathsf E_\gamma$-divergence exactly. Here, the shifts depend on past Gaussian increments, so $\mathbf Q$ is generally not Gaussian.  The next lemma shows that, despite this adaptivity, controlling the accumulated squared shift yields the same Gaussian bound on $\sE_\gamma(\mathbf Q\|\mathbf P)$.

\begin{lemma}
\label{lem:adaptive-gaussian-shift}
Let $\mathbf P=\mathcal N(0,I_d)^{\otimes k}$ and let $\mathbf Q$ be the law of $\widetilde W=(\widetilde W_0,\ldots,\widetilde W_{k-1})$. Suppose that, under $\mathbf Q$, the conditional distribution of $\widetilde W_t$ given $\widetilde W_0,\ldots,\widetilde W_{t-1}$ is $\mathcal N(h_t,I_d)$, where $h_t$ is a measurable function of $\widetilde W_0,\ldots,\widetilde W_{t-1}$. If $\sum_{t=0}^{k-1}\|h_t\|^2\le A^2$ $\mathbf Q$-almost surely, then, for every $\gamma\ge1$,
$$\sE_\gamma(\mathbf Q\|\mathbf P)\le\theta_\gamma(A).$$
\end{lemma}

We can now combine the pathwise construction with this lemma to derive a parametric bound on $\sK_{\mathbf B}^{k}(x,\cdot)$ and $\sK_{\mathbf B}^{k}(y,\cdot)$ parameterized by $r_0,\ldots,r_k$.

\begin{theorem}
\label{thm:radius-schedule}
Fix $x,y\in\mathcal K$ and a realized batch sequence $\mathbf B=(B_0,\ldots,B_{k-1})$. Let $r_0,\ldots,r_k$ be deterministic nonnegative numbers satisfying $r_0\ge\|x-y\|$ and $r_k=0$, and define $a_t\coloneqq\big(\omega_{B_t}(r_t)-r_{t+1}\big)_+$. Then, for every $\gamma\ge1$,
$$\sE_\gamma\Big(\sK_{\mathbf B}^k(x,\cdot)\Big\|\sK_{\mathbf B}^k(y,\cdot)\Big)\le\theta_\gamma\Big(\Big(\frac{1}{2\eta}\sum_{t=0}^{k-1}a_t^2\Big)^{1/2}\Big).$$
\end{theorem}

Theorem~\ref{thm:radius-schedule} reduces the problem of determining the contraction coefficient to choosing the radius schedule $r_0,\ldots,r_k$ so as to minimize the resulting sum of squared shifts. We next solve this optimization problem and derive the optimal values for $a_t$.

\subsection{Optimal shift allocation}
\label{sec:optimal-shift-allocation}
Suppose that every map $\psi_{B_t}$ is $c$-Lipschitz for some $c>0$. It follows that $\omega_{B_t}(r)\le cr$. Set $r_0=\|x-y\|$ and consider nonnegative numbers $\{a_t\}_{t=0}^{k-1}$ satisfying
\begin{equation}\label{eq:recursion} r_{t+1}=cr_t-a_t,\qquad 0\le a_t\le cr_t. \end{equation}
If $r_k=0$, then $(\omega_{B_t}(r_t)-r_{t+1})_+\le a_t$, so Theorem~\ref{thm:radius-schedule} applies with $\sum_{t=0}^{k-1}a_t^2$ as an upper bound on the squared shifts. Thus, the tightest bound in Theorem~\ref{thm:radius-schedule} is obtained by minimizing $\sum_t a_t^2$ subject to \eqref{eq:recursion} and the terminal condition $r_k=0$.
\begin{proposition}
\label{prop:optimal-shift-allocation}
Among all sequences $\{r_t\}_{t=0}^k$  and $\{a_t\}_{t=0}^{k-1}$ satisfying $r_0=\|x-y\|$, $r_k=0$, and \eqref{eq:recursion}, the minimum of $\sum_{t=0}^{k-1}a_t^2$ is
$$\min\sum_{t=0}^{k-1}a_t^2=\frac{\|x-y\|^2}{S_k(c)},\qquad S_k(c)\coloneqq\sum_{j=1}^k c^{-2j}.$$
The minimizing sequences \(\{a_t^*\}_{t=0}^{k-1}\) and
\(\{r_t^*\}_{t=0}^{k}\) are given by
$$a_t^*=\frac{\|x-y\|\,c^{-(t+1)}}{S_k(c)},\qquad r_t^*=\frac{\|x-y\|\,c^t}{S_k(c)}\sum_{j=t+1}^k c^{-2j}.$$
\end{proposition}
The optimizer has a simple interpretation. When $c=1$, $S_k(1)=k$ and $a_t^*=\|x-y\|/k$. Thus, in the non-expansive regime, the optimal construction spreads the displacement uniformly across the $k$ Gaussian increments. When $c>1$, the optimal shifts decrease with $t$: earlier shifts are more effective because they propagate through more subsequent deterministic updates.

Combining Proposition~\ref{prop:optimal-shift-allocation} with Theorem~\ref{thm:radius-schedule} gives the main contraction bound.

\begin{theorem}
\label{thm:multistep-egamma}
Fix a realized batch sequence $\mathbf B=(B_0,\ldots,B_{k-1})$ and suppose that every map $\psi_{B_t}$ is $c$-Lipschitz. Then, for every $x,y\in\mathcal K$ and every $\gamma\ge1$,
$$\sE_\gamma\big(\sK_{\mathbf B}^k(x,\cdot)\big\|\sK_{\mathbf B}^k(y,\cdot)\big)\le\theta_\gamma\Big(\frac{\|x-y\|}{\sqrt{2\eta S_k(c)}}\Big).$$
Moreover,
$$\eta_\gamma\big(\sK_{\mathbf B}^k\big)\le\theta_\gamma\Big(\frac{D}{\sqrt{2\eta S_k(c)}}\Big),$$
where $D$ is the diameter of $\mathcal K$.
\end{theorem}

The quantity $2\eta S_k(c)$ can be viewed as the effective Gaussian variance accumulated over the $k$ steps, accounting for Lipschitz propagation. Its behavior for $c<1$, $c=1$, and $c>1$ will determine the mixing regimes considered below.

\section{Mixing of Projected Langevin Monte Carlo}
\label{sec:plmc-mixing}

We now apply the multi-step contraction bound to the analysis of mixing time of P-LMC. We first consider smooth non-convex potentials, where the updates may be expansive. The resulting $\mathsf E_\gamma$-contraction yields explicit mixing-time bounds in $\mathsf E_\gamma$-divergence and TV, which we then extend to general $f$-divergences. We conclude with the convex case, where the same argument recovers the optimal rate of \cite{altschuler2022resolving}.

\subsection{\texorpdfstring{$\sE_\gamma$}{E-gamma}-mixing for non-convex potentials}
\label{sec:plmc-nonconvex}
Suppose that each $u_i$ is $M$-smooth. Then every batch gradient map $\psi_B$ is $c$-Lipschitz with $c\coloneqq1+\eta M$. The resulting contraction bound is conveniently expressed through the quantity
$$\Lambda\coloneqq D^2\big(M+\eta M^2/2\big).$$
\begin{theorem}
\label{thm:plmc-nonconvex-contraction}
Assume that each $u_i$ is $M$-smooth, and let $c=1+\eta M$. Then, for every $k\ge1$ and $\gamma\ge1$,
$$\eta_\gamma(\sK^k)\le\theta_\gamma(\delta_k),\qquad \delta_k\coloneqq\sqrt{\frac{\Lambda}{1-c^{-2k}}}.$$
\end{theorem}
The proof proceeds by first conditioning on a realized batch sequence and applying Theorem~\ref{thm:multistep-egamma}. Averaging over the batch randomness and using the joint convexity of $\mathsf E_\gamma$-divergence, together with $\|x-y\|\le D$ and the monotonicity of $\theta_\gamma$, yields the corresponding bound for the unconditional kernel. 

It is worth noting that $\delta_k\to\sqrt{\Lambda}$ as $k\to\infty$, and hence
$$\limsup_{k\to\infty}\eta_\gamma(\sK^k)\le\theta_\gamma(\sqrt{\Lambda})<1.$$
Thus smoothness alone yields a contraction bounded away from one after sufficiently many steps, even though the deterministic updates may be expansive. Unlike the non-expansive case, however, the upper bound $\theta_\gamma(\delta_k)$ does not vanish as $k\to\infty$, but approaches the positive limit $\theta_\gamma(\sqrt{\Lambda})$. Consequently, the direct \(k\)-step bound in Theorem ~\ref{thm:plmc-nonconvex-contraction} cannot by itself drive the divergence arbitrarily close to zero. To obtain mixing to any prescribed $\varepsilon$, we first choose a block length $\ell$ for which the contraction is close to this limiting value, and then iterate that block contraction geometrically. Specifically, for every $\ell\ge1$, Theorem~\ref{thm:plmc-nonconvex-contraction} gives $\eta_\gamma(\sK^\ell)\le\theta_\gamma(\delta_\ell)$.

\begin{theorem}
\label{thm:nonconvex-egamma-mixing}
Under the assumptions of Theorem~\ref{thm:plmc-nonconvex-contraction}, for every $\gamma\ge1$, $\varepsilon\in(0,1)$, and $\ell\ge1$,
$$T_{\mathrm{mix},\mathsf E_\gamma}(\varepsilon)\le\ell\Big\lceil\frac{\log(1/\varepsilon)}{-\log\theta_\gamma(\delta_\ell)}\Big\rceil.$$
Consequently,
$$T_{\mathrm{mix},\mathsf E_\gamma}(\varepsilon)\le\inf_{\ell\ge1}\ell\Big\lceil\frac{\log(1/\varepsilon)}{-\log\theta_\gamma\big(\sqrt{\Lambda/(1-c^{-2\ell})}\big)}\Big\rceil.$$
\end{theorem}
The proof uses submultiplicativity of the contraction coefficient:
$\eta_\gamma(\sK^{m\ell})\le\eta_\gamma(\sK^\ell)^m.$
Hence, $\ell$ is the length of each block and $m$ is the number of blocks, so the total number of P-LMC iterations is $m\ell$. Choosing $m$ so that $\eta_\gamma(\sK^\ell)^m\le\varepsilon$ gives the first bound, and optimizing over $\ell$ gives the second.

To obtain a more explicit bound, define
$$\ell_\Lambda\coloneqq1\vee\Big\lceil\frac{\log\sqrt{1+\Lambda}}{\log c}\Big\rceil.$$
Then $c^{-2\ell_\Lambda}\le1/(1+\Lambda)$, and hence $\delta_{\ell_\Lambda}\le\sqrt{1+\Lambda}$.
\begin{corollary}
\label{cor:nonconvex-egamma-explicit}
For every $\gamma\ge1$ and $\varepsilon\in(0,1)$,
$$T_{\mathrm{mix},\mathsf E_\gamma}(\varepsilon)\le\ell_\Lambda\Big\lceil\frac{\log(1/\varepsilon)}{-\log\theta_\gamma(\sqrt{1+\Lambda})}\Big\rceil.$$
Moreover,
$$T_{\mathrm{mix},\mathsf E_\gamma}(\varepsilon)\lesssim_{\gamma,c}\log\frac{e}{\varepsilon}\,\log(e+\Lambda)\,\sqrt{1+\Lambda}\,e^{\Lambda/8}.$$
In particular, for $\Lambda\ge2$,
$$T_{\mathrm{mix},\mathsf E_\gamma}(\varepsilon)\lesssim_{\gamma,c}\log\frac{e}{\varepsilon}\,\log\Lambda\,\sqrt{\Lambda}\,e^{\Lambda/8}.$$
\end{corollary}
The choice of $\ell_\Lambda$ brings the block contraction within a constant factor of its limiting value while keeping the block length logarithmic in $\Lambda$. The mixing time is then determined by this block length and by the gap $1-\theta_\gamma(\sqrt{1+\Lambda})$. 
Since $\mathsf E_1=\mathsf{TV}$, we immediately obtain the corresponding TV mixing bound.

The exponential dependence on $\Lambda$ comes from the limiting block contraction. At $\gamma=1$, the bound in Theorem~\ref{thm:plmc-nonconvex-contraction} approaches $\theta_1(\sqrt{\Lambda})$, and
$1-\theta_1(\sqrt{\Lambda})=2Q\Big(\frac{\sqrt{\Lambda}}{2}\Big).$
Thus, for large $\Lambda$, the number of blocks needed for a constant-factor reduction is of order $\sqrt{\Lambda}e^{\Lambda/8}$. The additional $\log\Lambda$ factor comes from the block length $\ell_\Lambda$ required to bring the finite-step separation within a constant factor of its limiting value. Section \ref{sec:lower-bound} shows that the exponential dependence $e^{\Lambda/8}$ is unavoidable.

\subsection{From \texorpdfstring{$\sE_\gamma$}{E-gamma}-mixing to \texorpdfstring{$f$}{f}-divergence mixing}
\label{sec:plmc-other-divergences}

Theorem~\ref{thm:plmc-nonconvex-contraction} controls the contraction coefficient of a P-LMC block $\eta_\gamma(\sK^{\ell_\Lambda})\le\theta_\gamma(\sqrt{1+\Lambda})$ for the entire profile $\gamma\geq 1$. The right-hand side is exactly the profile of the $\mathsf E_\gamma$-divergence of two unit-variance Gaussian distributions whose means are separated by $\sqrt{1+\Lambda}$. This allows us to translate mixing time in $\sE_\gamma$-divergence to general $f$-divergence automatically. 

For an $f$-divergence $D_f$, we define  
$$T_{\mathrm{mix},D_f}(\varepsilon)\coloneqq \min\left\{k:D_f(\mu_k\|\pi^\eta)\vee D_f(\pi^\eta\|\mu_k)\le\varepsilon, \forall \mu_0\right\}.$$
We also define the corresponding Gaussian-shift profile
$$G_f(r)\coloneqq D_f\big(\mathcal N(r,1)\big\|\mathcal N(0,1)\big).$$
\begin{proposition}[Gaussian reduction]
\label{prop:gaussian-f-reduction}
Let $\mu,\nu$ be probability measures and suppose that, for some $r\ge0$,
$$\sE_\gamma(\mu\|\nu)\vee\sE_\gamma(\nu\|\mu)\le\theta_\gamma(r),\qquad \gamma\ge1.$$
If $f:(0,\infty)\to\mathbb R$ is twice continuously differentiable and $G_f(r)<\infty$, then
$$D_f(\mu\|\nu)\vee D_f(\nu\|\mu)\le G_f(r).$$
\end{proposition}
Applying Proposition~\ref{prop:gaussian-f-reduction} to one block of P-LMC gives, uniformly over $x\in\mathcal K$,
$$D_f\big(\sK^{\ell_\Lambda}(x,\cdot)\big\|\pi^\eta\big)\vee D_f\big(\pi^\eta\big\|\sK^{\ell_\Lambda}(x,\cdot)\big)\le G_f(\sqrt{1+\Lambda}).$$
This naturally leads to a two-stage argument. The first block of length $\ell_\Lambda$ places the chain within the Gaussian $f$-divergence bound above, while each subsequent block contracts the remaining divergence geometrically. This yields the following mixing-time bound.

\begin{theorem}
\label{thm:nonconvex-f-mixing}
Let $f$ satisfy the assumptions of Proposition~\ref{prop:gaussian-f-reduction}. For $k\ge\ell_\Lambda$, let $m=\lfloor k/\ell_\Lambda\rfloor$. Then, for any initial distribution $\mu_0$, with $\mu_k=\mu_0\sK^k$,
$$D_f(\mu_k\|\pi^\eta)\vee D_f(\pi^\eta\|\mu_k)\le G_f(\sqrt{1+\Lambda})\big(\theta_1(\sqrt{1+\Lambda})\big)^{m-1}.$$
Consequently,
$$T_{\mathrm{mix},D_f}(\varepsilon)\le\ell_\Lambda\Bigg[1+\Bigg\lceil\frac{\log_+\big(G_f(\sqrt{1+\Lambda})/\varepsilon\big)}{-\log\theta_1(\sqrt{1+\Lambda})}\Bigg\rceil\Bigg].$$
If $c$ is fixed and $\Lambda\ge2$, then
$$T_{\mathrm{mix},D_f}(\varepsilon)\lesssim_c\log\Lambda\,\sqrt{\Lambda}\,e^{\Lambda/8}\log\Big(e+\frac{G_f(\sqrt{1+\Lambda})}{\varepsilon}\Big).$$
\end{theorem}
Theorem~\ref{thm:nonconvex-f-mixing} gives explicit bounds once the Gaussian profile $G_f$ is evaluated for the divergence of interest.

\begin{corollary}
\label{cor:nonconvex-specific-divergences}
Suppose $\Lambda\ge2$. For every $\varepsilon>0$, we have
$$T_{\mathrm{mix},\mathsf{KL}}(\varepsilon)\lesssim_c\log\Lambda\,\sqrt{\Lambda}\,e^{\Lambda/8}\Big(\log\Lambda+\log\big(e+1/\varepsilon\big)\Big),$$
and
$$T_{\mathrm{mix},\chi^2}(\varepsilon)\lesssim_c\log\Lambda\,\sqrt{\Lambda}\,e^{\Lambda/8}\Big(\Lambda+\log\big(e+1/\varepsilon\big)\Big).$$
Moreover, for R\'enyi divergence $D_\alpha$ with $\alpha>1$,
$$T_{\mathrm{mix},D_\alpha}(\varepsilon)\lesssim_c\log\Lambda\,\sqrt{\Lambda}\,e^{\Lambda/8}\Big(\alpha^2\Lambda+\log\big(e+1/\varepsilon\big)\Big).$$
\end{corollary}

This should be contrasted with Altschuler and Talwar~\cite[Corollary~3.3]{altschuler2022resolving}, who show under convexity that
$T_{\mathrm{mix},\mathsf{KL}}(\varepsilon)$ and $T_{\mathrm{mix},\chi^2}(\varepsilon)$ are of order $(D^2/\eta)\log(1/\varepsilon)$, while $T_{\mathrm{mix},D_\alpha}(\varepsilon)$ is of order $(D^2/\eta)(\alpha+\log(1/\varepsilon))$. Our bounds reveal a qualitatively different behavior without convexity. Indeed, the common mixing scale becomes $\log\Lambda\,\sqrt{\Lambda}\,e^{\Lambda/8}$, with additional factors $\log\Lambda$, $\Lambda$, and $\alpha^2\Lambda$ for KL, $\chi^2$, and $D_\alpha$, respectively. Section~\ref{sec:lower-bound} shows that this exponential dependence is unavoidable in general.

\subsection{The convex case: recovery of the Altschuler--Talwar rate}
\label{sec:plmc-convex}
Suppose that every $u_i$ is convex and $M$-smooth and that $\eta\le2/M$. Then every batch gradient map $\psi_B$ is non-expansive, so Theorem~\ref{thm:multistep-egamma} applies with $c=1$ and $S_k(1)=k$.
\begin{corollary}\label{cor:convex-plmc}
For every $k\ge1$ and $\gamma\ge1$,
$$\eta_\gamma(\sK^k)\le\theta_\gamma\Big(\frac{D}{\sqrt{2\eta k}}\Big).$$
In particular,
$$\sup_{x\in\mathcal K}\TV\big(\sK^k(x,\cdot),\pi^\eta\big)\le\theta_1\Big(\frac{D}{\sqrt{2\eta k}}\Big).$$
\end{corollary}
Choose $k_0$ so that $\theta_1(D/\sqrt{2\eta k_0})\le1/4$. Since $\theta_1(r) = 1 - 2Q(r/2)$, it can be verified that $k_0\asymp D^2/\eta$ whenever $D^2/\eta\ge1$. This gives $T_{\mathrm{mix},\mathsf{TV}}(1/4)\lesssim D^2/\eta$. Consequently for every $\varepsilon\in(0,1)$, $$T_{\mathrm{mix},\mathsf{TV}}(\varepsilon)\lesssim\frac{D^2}{\eta}\left\lceil\log\frac1\varepsilon\right\rceil, \qquad \frac{D^2}{\eta}\ge1,$$
recovering the optimal convex rate of \cite{altschuler2022resolving}. Thus the same multi-step contraction bound recovers the optimal convex behavior when $c=1$, while also extending to the expansive regime $c>1$ considered above.

\section{Lower Bound}
\label{sec:lower-bound}
We now show that the exponential dependence on $\Lambda$ in the preceding mixing bounds cannot, in general, be removed under smoothness alone. To do so, it suffices to consider a one-dimensional concave quadratic potential. Let $\mathcal K=[-R,R]$, where $R=D/2$, and set $u(x)\coloneqq-Mx^2/2$. With $c\coloneqq1+\eta M>1$, the corresponding P-LMC chain is
$$X_{t+1}=\Pi_{[-R,R]}\big(cX_t+\sqrt{2\eta}\,Z_t\big),\qquad Z_t\overset{\mathrm{iid}}{\sim}\mathcal N(0,1),$$
and $\Lambda=\frac{D^2(c^2-1)}{2\eta}.$
The deterministic update pushes positive states toward $R$ and negative states toward $-R$; thus, moving from one half of the interval to the other requires a sufficiently large Gaussian fluctuation.

This construction is similar in spirit to the lower-bound example of Altschuler and Talwar~\cite[Theorem~3.2]{altschuler2022resolving}: both reduce the mixing problem to reachability across a one-dimensional interval. Their example has zero potential, so the lower bound comes from the time required for the chain to move across the interval by Gaussian noise alone. Here, the concave quadratic creates an outward drift, making transitions between the two halves exponentially rare in $\Lambda$.

The transition kernel is invariant under reflection about the origin. Since $\pi^\eta$ is unique, it is therefore symmetric. Moreover, the one-step kernel has no atom at $0$, so stationarity implies $\pi^\eta(\{0\})=0$. Hence, $\pi^\eta([-R,0])=\pi^\eta([0,R])=\frac12.$
The key estimate is that, starting from $R$, the probability of reaching the non-positive half of the interval within $k$ steps is at most $2kQ(\sqrt{\Lambda}/2)$; see Lemma~\ref{lem:concave-crossing} in Appendix~\ref{app:concave-crossing}. This immediately gives the desired mixing lower bound.
\begin{proposition}
\label{prop:concave-egamma-lower}
For every $\gamma\ge1$ and $k\ge1$,
$$\sE_\gamma\big(\pi^\eta\big\|\sK^k(R,\cdot)\big)\ge\frac12-2\gamma kQ\Big(\frac{\sqrt{\Lambda}}{2}\Big).$$
Consequently, for every $\varepsilon\in(0,1/2)$,
$$T_{\mathrm{mix},\mathsf E_\gamma}(\varepsilon)\gtrsim\frac{1-2\varepsilon}{\gamma}\sqrt{\Lambda}\,e^{\Lambda/8}.$$
\end{proposition}

Combining Proposition~\ref{prop:concave-egamma-lower} with Corollary~\ref{cor:nonconvex-egamma-explicit}, for fixed $\gamma\ge1$, $c>1$, $\varepsilon\in(0,1/2)$, and $\Lambda\ge2$ yields,
$$\sqrt{\Lambda}\,e^{\Lambda/8}\lesssim_{\gamma,\varepsilon}T_{\mathrm{mix},\mathsf E_\gamma}(\varepsilon)\lesssim_{\gamma,c}\log\frac{e}{\varepsilon}\,\log\Lambda\,\sqrt{\Lambda}\,e^{\Lambda/8}.$$
In particular, for TV mixing at constant error,
$$\log T_{\mathrm{mix},\mathsf{TV}}(1/4)=\frac{\Lambda}{8}+\frac12\log\Lambda+O_c(\log\log\Lambda),$$
as $\Lambda\to\infty$.
Thus, the factor $e^{\Lambda/8}$ is unavoidable without additional structure on the potential, and our upper bound is sharp up to a logarithmic factor in $\Lambda$. In particular, the exponential dependence on $\Lambda$ cannot in general be replaced by a subexponential one.

\section{Extensions}
\label{sec:extensions}
The preceding mixing bounds control every realized batch map by a common Lipschitz constant. This worst-case control is natural when all batches satisfy the same smoothness assumption, but it can be conservative when different batches have substantially different contraction properties. The adaptive Gaussian-shift construction is pathwise and does not require a common Lipschitz constant. We first exploit this to obtain geometric mixing when the random batch maps are contractive only on average, even though some realized batches may be expansive. We then specialize the same framework to strongly convex potentials.

\subsection{Mixing under average batch contraction}
\label{sec:extension-random-batch}

The analysis here differs from the preceding one in an important way. There, every batch map was controlled by the same worst-case constant $c=1+\eta M$. Here we allow the Lipschitz constant to depend on the random batch and exploit its distribution.

Let $\{B_t\}$ be an i.i.d.\ batch sequence, independent of the Gaussian noises, and suppose that each batch map $\psi_B$ is $c_B$-Lipschitz for some $c_B>0$. The resulting P-LMC kernel remains time-homogeneous because the batches are drawn independently from the same distribution at every step. We begin with the corresponding pathwise contraction bound.

\begin{proposition}\label{prop:random-batch-extension}
For a realized batch sequence $\mathbf B=(B_0,\ldots,B_{k-1})$, define
$S_k(\mathbf B)\coloneqq\sum_{t=0}^{k-1}\prod_{j=0}^t c_{B_j}^{-2}.$
Then, for every $x,y\in\mathcal K$ and $\gamma\ge1$,
$$\sE_\gamma\big(\sK_{\mathbf B}^k(x,\cdot)\big\|\sK_{\mathbf B}^k(y,\cdot)\big)\le\theta_\gamma\Big(\frac{\|x-y\|}{\sqrt{2\eta S_k(\mathbf B)}}\Big).$$
Consequently,
$$\sE_\gamma\big(\sK^k(x,\cdot)\big\|\sK^k(y,\cdot)\big)\le\mathbb E_{\mathbf B}\Big[\theta_\gamma\Big(\frac{\|x-y\|}{\sqrt{2\eta S_k(\mathbf B)}}\Big)\Big].$$
\end{proposition}

Proposition~\ref{prop:random-batch-extension} becomes particularly useful when no deterministic contraction factor controls every batch. For $p\in(0,1]$, define
$\rho_p\coloneqq\mathbb E[c_B^p].$
The following result shows that $\rho_p<1$ is sufficient for geometric mixing, even when $c_B>1$ with positive probability.

\begin{corollary}\label{cor:average-batch-contraction}
Suppose that $\rho_p\coloneqq\mathbb E[c_B^p]<1$ for some $p\in(0,1]$. Then, for every $k\ge1$,
$$\eta_1(\sK^k)\le\Big(\frac{D}{\sqrt{4\pi\eta}}\Big)^p\rho_p^k.$$
Consequently, for every $\varepsilon\in(0,1)$,
$$T_{\mathrm{mix},\mathsf{TV}}(\varepsilon)\lesssim\frac{1}{1-\rho_p}\log\Big(e+\frac{(D/\sqrt{\eta})^p}{\varepsilon}\Big).$$
\end{corollary}

This result can give geometric mixing even when $\sup_B c_B>1$, so that a worst-case analysis would place the chain in the expansive regime of Section~\ref{sec:plmc-nonconvex}. The condition $\rho_p<1$ instead captures the cumulative effect of the random batch maps: occasional expansive steps are allowed as long as they are sufficiently offset by contractive ones. For a finite family of batches, $\mathbb E[\log c_B]<0$ implies $\rho_p<1$ for some sufficiently small $p>0$, giving a natural average-contraction criterion.

It is worth noting that this regime is not covered by the P-LMC mixing results of Altschuler and Talwar~\cite{altschuler2022resolving} or Bravo et al.~\cite{bravo2025mixing}. Their mixing theorems impose regularity conditions that control every realized batch map individually: the former uses convexity or strong convexity to obtain uniform non-expansiveness or contraction, while the stochastic-gradient extension of the latter uses a common modulus of continuity for the associated gradient maps. Corollary~\ref{cor:average-batch-contraction}, by contrast, requires no uniform contraction: individual batches may be expansive, and only the distributional condition $\mathbb E[c_B^p]<1$ is imposed.

\subsection{Strongly convex potentials}
\label{sec:extension-strongly-convex}

Our analysis becomes substantially sharper when the gradient maps are contractive. Suppose each $u_i$ is $m$-strongly convex and $M$-smooth, with $0<\eta\le 2/(m+M)$. Then every batch potential inherits these properties, so its gradient map $\psi_B$ is $q$-contractive with $q=1-\eta m$ (see Lemma~\ref{lem:batch-map-lipschitz}). Specializing Theorem~\ref{thm:multistep-egamma} to $c=q$ and using $S_k(q)=\tfrac{1-q^{2k}}{q^{2k}(1-q^2)}$ yields the following result.

\begin{corollary}\label{cor:strongly-convex-extension}
Suppose each $u_i$ is $m$-strongly convex and $M$-smooth, $0<\eta\le2/(m+M)$, and $q=1-\eta m$. Then, for every $x,y\in\mathcal K$, $k\ge1$, and $\gamma\ge1$,
$$\sE_\gamma\big(\sK^k(x,\cdot)\big\|\sK^k(y,\cdot)\big)\le\theta_\gamma\Big(\|x-y\|q^k\sqrt{\frac{1-q^2}{2\eta(1-q^{2k})}}\Big).$$
Moreover, for every $\varepsilon\in(0,1)$,
\begin{align*}
T_{\mathrm{mix},\mathsf{TV}}(\varepsilon)
&\lesssim\frac{1}{1-q}\log\Big(e+\frac{D}{\varepsilon}\sqrt{\frac{1-q^2}{\eta}}\Big) \lesssim\frac{1}{\eta m}\log\Big(e+\frac{D\sqrt m}{\varepsilon}\Big).
\end{align*}
\end{corollary}
The geometric behavior agrees with the strongly convex analysis of Altschuler and Talwar~\cite[Theorem~4.1]{altschuler2022resolving}. Under $0<\eta\le2/(m+M)$, their contraction factor $c_*=\max_{\lambda\in\{m,M\}}|1-\eta\lambda|$ reduces to $q=1-\eta m$. Their TV bound is of order $\log_{1/q}(D/(\eta\varepsilon))$, whereas Corollary~\ref{cor:strongly-convex-extension} gives a bound of sharper scale $\frac{D\sqrt m}{\varepsilon}$ inside the logarithm.
Thus, both exhibit geometric mixing on the time scale $1/(\eta m)$, while our bound gives a sharper dependence inside the logarithm.

The contrast with the expansive regime is transparent from $S_k(c)$. When $c>1$, $S_k(c)$ remains bounded as $k\to\infty$, leaving a non-vanishing Gaussian separation and, in the worst case, exponentially slow mixing. When $c<1$, $S_k(c)$ grows exponentially, so the effective separation decays geometrically. 

Our adaptive Gaussian-shift framework therefore covers average contraction across random batches as well as all three uniform Lipschitz regimes: $c<1$ gives geometric mixing, $c=1$ recovers the convex rate, and $c>1$ yields the smooth non-convex behavior developed in Section~\ref{sec:plmc-nonconvex}. This unified treatment is similar in nature to Bravo et al.~\cite{bravo2025mixing}, whose modulus-of-continuity framework also encompasses contractive, non-expansive, and expansive deterministic updates. In contrast, our analysis yields a single explicit $\mathsf E_\gamma$-contraction formula across these regimes and, in the expansive case, leads to the correct exponential dependence established in Section~\ref{sec:lower-bound}.

\bibliographystyle{IEEEtran}

\bibliography{biblio}

\clearpage
\appendix
\thispagestyle{empty}

\onecolumn
\supplementarytitle{Supplementary Materials}

\section{Additional Related Work}
\label{app:related-work}

\paragraph{Projected Langevin algorithms and convex sampling.}
Early analyses of projected Langevin algorithms studied convergence to a prescribed log-concave target distribution. Bubeck, Eldan, and Lehec~\cite{bubeck2018sampling} introduced projected LMC for sampling from smooth log-concave distributions supported on convex bodies and obtained polynomial-time guarantees. A large subsequent literature developed non-asymptotic guarantees for LMC and related algorithms under convexity and strong convexity; see, e.g., \cite{dalalyan2017theoretical} and references therein. These results typically control the distance to the target distribution of the continuous Langevin diffusion and therefore combine the mixing of the discrete chain with its discretization bias. Our objective is different: following Altschuler and Talwar~\cite{altschuler2022resolving}, we isolate the mixing of the discrete-time chain to its own stationary distribution $\pi^\eta$.

\paragraph{PABI and mixing to the discretized stationary distribution.}
Privacy amplification by iteration was introduced by Feldman et al.~\cite{feldman2018privacy} to quantify privacy amplification in contractive noisy iterations. Altschuler and Talwar~\cite{altschuler2022resolving} brought this technique to Langevin mixing. For smooth convex potentials on a bounded domain, they prove
$$T_{\mathrm{mix},\mathsf{TV}}(1/4)\asymp\frac{D^2}{\eta},$$
with matching upper and lower bounds, and obtain corresponding guarantees for KL, $\chi^2$, Hellinger, and R\'enyi divergences. Their result allows stochastic mini-batch gradients as long as every component potential is convex and smooth. Under strong convexity, the deterministic updates are uniformly contractive and the mixing time becomes geometric. Our multi-step Gaussian-shift bound recovers these two regimes by taking $c=1$ and $c<1$, respectively.

Bravo et al.~\cite{bravo2025mixing} substantially extend the PABI analysis by replacing non-expansiveness with a general modulus of continuity. Their argument formulates the best PABI-based divergence estimate as an optimization over the shifts introduced along the iteration. For moduli of the form $\phi(\delta)=\sqrt{c\delta^2+h}$, this optimization can be solved explicitly. This covers convex nonsmooth and weakly smooth potentials as well as smooth strongly dissipative potentials. In the latter case, their assumption
$\langle\nabla u(x)-\nabla u(y),x-y\rangle\ge-\lambda+\kappa\|x-y\|^2$
and $\beta$-smoothness yield $c=1-2\eta\kappa+\eta^2\beta^2$ and $h=2\eta\lambda$. When $c<1$, they obtain a TV mixing bound whose dependence on the non-convexity parameter $\lambda$ is exponential. Their result therefore demonstrates that PABI can go beyond globally non-expansive iterations, but the non-convex mixing theorem retains a dissipative structure that contracts sufficiently separated trajectories. Our smooth non-convex result removes this assumption entirely and allows the deterministic map to have the global Lipschitz factor $1+\eta M>1$.

To make the comparison explicit, we specialize Theorem~20 of Bravo et al.~\cite{bravo2025mixing} to our full-gradient setting by taking $\beta=M$ and keeping the same domain $\mathcal{K}$, diameter $D$, and step size $\eta$. By smoothness, for any $x,y\in\mathcal{K}$ and $\kappa>0$,
\[
\begin{aligned}
\langle\nabla u(x)-\nabla u(y),x-y\rangle
&\ge -M\|x-y\|^2 \ge \kappa\|x-y\|^2-(M+\kappa)D^2.
\end{aligned}
\]
Thus, their dissipativity condition holds with $\lambda=(M+\kappa)D^2$. To distinguish their parameter from our Lipschitz factor $c=1+\eta M$, write $\tilde{c}:=1-2\eta\kappa+\eta^2M^2$. Choosing
$ \frac{\eta M^2}{2}<\kappa< \frac{\eta M^2}{2}+\frac{1}{2\eta} $
ensures that $0<\tilde{c}<1$. Solving for $\kappa$ and substituting into $\lambda$ yields
\[
\begin{aligned}
\lambda
&=D^2\left(M+\frac{\eta M^2}{2}\right)
+\frac{D^2(1-\tilde{c})}{2\eta} =\Lambda+\frac{D^2(1-\tilde{c})}{2\eta}.
\end{aligned}
\]
Consequently, the exponential factor in their mixing-time upper bound satisfies
$ \left(\frac{e}{1-\tilde{c}}\right)^{\lambda/2}
\ge e^{\lambda/2}>e^{\Lambda/2},$
whereas our upper bound has exponential factor $e^{\Lambda/8}$.

There are two further differences. First, the strongly dissipative mixing theorem of Bravo et al.\ treats the full-gradient projected Langevin chain. Their stochastic-gradient mixing extension is stated for convex weakly smooth component functions; their separate noisy-SGD privacy analysis uses Poisson minibatching. Our contraction theorem is conditional on an arbitrary realized batch sequence and therefore applies directly to i.i.d.\ batches drawn from any fixed distribution. Second, Bravo et al.\ establish upper bounds but do not provide a matching lower bound for their strongly dissipative non-convex mixing result. Our concave quadratic example gives
$$\sqrt{\Lambda}e^{\Lambda/8}\lesssim T_{\mathrm{mix},\mathsf{TV}}(1/4)\lesssim_c\log\Lambda\,\sqrt{\Lambda}e^{\Lambda/8},$$
showing that exponential dependence on the smooth non-convex parameter is unavoidable in general.

Our adaptive-shift construction is also different from the PABI interpolation. PABI propagates a shifted R\'enyi divergence through the iterations, balancing the geometric shift against the divergence accumulated from Gaussian noise. Bravo et al.\ optimize this stepwise tradeoff under a given modulus of continuity. We instead regard all Gaussian increments as a single noise path. We shift this path predictably so that a trajectory from one initialization exactly reaches the endpoint of the trajectory from another initialization. Data processing reduces the endpoint divergence to the divergence between the two noise-path laws, and the adaptive Gaussian-shift lemma controls this divergence entirely through the accumulated squared shift. The resulting deterministic shift-allocation problem admits a closed form for Lipschitz maps. Working with $\mathsf E_\gamma$ additionally retains the full Gaussian testing profile, which gives TV directly and can subsequently be converted to other $f$-divergences.

Bok et al.~\cite{bok2024shifted} introduce shifted interpolation to quantify the privacy loss of the final iterate of noisy gradient methods. Rather than directly comparing two trajectories generated on neighboring datasets for differential privacy analysis, they construct an auxiliary trajectory that starts on one trajectory and ends on the other. By appropriately distributing Gaussian shifts across iterations, they bound the distinguishability of the final-iterate distributions. The cumulative effect of these shifts is controlled using the fully adaptive composition theorem of Smith and Thakurta~\cite{smith2022fully}, which establishes that the sum-of-squares composition rule for Gaussian differential privacy remains valid even when the per-step privacy parameters are chosen adaptively. While the shifted interpolation framework accommodates general Lipschitz maps, the main privacy results of Bok et al.\ exploit the non-expansiveness of gradient updates induced by convexity.

Our work builds on these ideas but addresses a fundamentally different question: how quickly does P-LMC forget its initialization when the underlying gradient dynamics may amplify, rather than reduce, the distance between trajectories? By optimally allocating adaptive Gaussian shifts across iterations, we show that the cumulative effect of Gaussian noise can overcome this expansion, yielding multi-step contraction and nearly tight TV mixing-time bounds without any convexity assumption on the potential.

\textbf{One-step versus multi-step contraction.}
Daeijavad and Asoodeh~\cite{daeijavad2026local} also exploit
$\sE_\gamma$-contraction to study the mixing of P-LMC. Their approach
relies on bounding the \textit{one-step} contraction coefficient and invoking
submultiplicativity, i.e., $\eta_\gamma(\sK^k)\leq[\eta_\gamma(\sK)]^k$.
For $c=1+\eta M>1$, their one-step approach and our multi-step
approach in Theorem~\ref{thm:plmc-nonconvex-contraction} yield,
respectively,
$$\eta_\gamma(\sK^k)\leq \Big[\theta_\gamma\big(\sqrt{\Lambda+D^2/(2\eta)}\big)\Big]^k,
\qquad \eta_\gamma(\sK^k) \leq \theta_\gamma\Big(\sqrt{\frac{\Lambda}{1-c^{-2k}}}\Big).$$
In fact, taking $\ell=\gamma=1$ in
Theorem~\ref{thm:nonconvex-egamma-mixing} recovers their TV mixing bound. The key distinction is that the one-step approach quantifies
the effect of Gaussian smoothing at each iteration separately,
whereas our approach optimally distributes adaptive Gaussian shifts
across iterations, thereby exploiting the cumulative effect of the
injected noise. As a result, the squared separation governing the
Gaussian contraction decreases from $\Lambda+D^2/(2\eta)$ at
$k=1$ to $\Lambda$ as $k\to\infty$.
For fixed $c>1$, a block length of order $\log\Lambda$ suffices
to reduce this squared separation to $\Lambda+O(1)$. Using
$\theta_1(r)=1-2Q(r/2)$ and the Gaussian tail asymptotics, this
improves the exponential factor in the upper bound on
$T_{\mathrm{mix},\mathrm{TV}}(1/4)$ from
$\exp\big(\frac{\Lambda}{8}+\frac{\Lambda}{8(c^2-1)}\big)$
to $\exp(\Lambda/8)$, at the cost of only a logarithmic
multiplicative factor. Our lower bound shows that this improved
exponential dependence on $\Lambda$ is unavoidable in general.

\paragraph{Non-convex Langevin and stochastic-gradient dynamics.}
A separate literature studies non-convex Langevin and SGLD under structural conditions that guarantee ergodicity or convergence to the target diffusion. Raginsky et al.~\cite{raginsky2017non} analyze non-convex SGLD through comparison with the continuous Langevin diffusion under dissipativity and regularity conditions. Li, Liu, and Wang~\cite{li2024geometric} establish geometric $W_1$ ergodicity for random-minibatch SGLD using reflection coupling when the objective is convex outside a compact region. These results allow meaningful non-convexity, but rely on global recurrence or dissipativity conditions and use Wasserstein-type contraction. Pang et al.~\cite{pang2025projected} study a projected Langevin scheme for non-convex, possibly super-linear potentials and obtain total-variation approximation guarantees to the invariant distribution of the underlying diffusion. Their projection, assumptions, and objective are different from ours: we study the mixing of the standard projected discrete chain to its own stationary distribution under smoothness alone.

\paragraph{Random updates and average contraction.}
The principle that random Lipschitz iterations may converge even when individual maps are expansive is classical in the theory of iterated random functions; see, e.g., Diaconis and Freedman~\cite{diaconis1999iterated}. Our average-batch extension is a P-LMC-specific quantitative consequence of this principle. If $c_B$ denotes a Lipschitz constant of the realized batch update and $\mathbb E[c_B^p]<1$ for some $p\in(0,1]$, then we obtain the explicit TV contraction
$$\eta_1(\sK^k)\le\Big(\frac{D}{\sqrt{4\pi\eta}}\Big)^p\big(\mathbb E[c_B^p]\big)^k,$$
even if $c_B>1$ for some batches. This condition is different from the ``average smoothness'' assumptions recently considered for strongly log-concave LMC and SGLD~\cite{dalalyan2026improved}, where the objective is to replace a worst-case coordinate or component smoothness constant by an averaged smoothness quantity in Wasserstein discretization bounds. Here averaging occurs over the multiplicative contraction factors of the random batch updates and directly controls geometric TV mixing of the discrete chain.

\section{Properties of \texorpdfstring{$\theta_\gamma(r)$}{theta sub gamma(r)}}
\label{app:properties}

\subsection{Monotonicity of \texorpdfstring{$\theta_\gamma(r)$}{theta sub gamma(r)}}

\textit{In this section, we show that $\theta_\gamma(r)$ is monotone in both $\gamma$ and $r$.}

\begin{lemma}
\label{lem:monotonetheta}
For \(r>0\) and \(\gamma\geq 1\), the function
\[
\theta_\gamma(r)
\coloneqq
Q\left(\frac{\log\gamma}{r}-\frac r2\right)
-\gamma Q\left(\frac{\log\gamma}{r}+\frac r2\right)
\]
is strictly increasing in \(r\) and strictly decreasing in \(\gamma\).
\end{lemma}

\begin{proof}
Let
$a \coloneqq \frac{\log\gamma}{r}-\frac r2$, and $b \coloneqq \frac{\log\gamma}{r}+\frac r2.$
Observe that $b^2-a^2=2\log\gamma$.

Hence, denoting by \(\phi(x)=\frac{1}{\sqrt{2\pi}}e^{-x^2/2}\) the standard Gaussian density,
\[
\frac{\phi(b)}{\phi(a)}
=
\frac{e^{-b^2/2}}{e^{-a^2/2}}
=
e^{-(b^2-a^2)/2}
=
e^{-\log\gamma}
=
\frac1\gamma.
\]

We first show monotonicity with respect to \(r\). Since \(Q'(x)=-\phi(x)\),
\begin{align*}
\frac{\partial}{\partial r}\theta_\gamma(r)
&=
\phi(a)\left(\frac{\log\gamma}{r^2}+\frac12\right)
+
\gamma\phi(b)\left(\frac12-\frac{\log\gamma}{r^2}\right)=\phi(a)>0.
\end{align*}
Thus, \(r\mapsto\theta_\gamma(r)\) is strictly increasing.

Next, differentiating with respect to \(\gamma\), we obtain
\begin{align*}
\frac{\partial}{\partial\gamma}\theta_\gamma(r)
=
-\frac{1}{\gamma r}\phi(a)
- \left(Q(b)+\gamma\left[-\phi(b)\right]\frac{1}{\gamma r}\right)= -Q(b)<0.
\end{align*}
Therefore, \(\gamma\mapsto\theta_\gamma(r)\) is strictly decreasing.
\end{proof}

\subsection{Tail bounds for \texorpdfstring{$\theta_\gamma(r)$}{theta sub gamma(r)}}

\textit{In this section, we derive a Gaussian-type lower bound for $1-\theta_\gamma(r)$ and the corresponding upper bound for $1/(-\log\theta_\gamma(r))$, for $r\ge1$.}

\begin{lemma}
\label{lem:theta-gamma-tail-bound}
Fix $\gamma\ge1$. Then, for every $r\ge1$,
\[
1-\theta_\gamma(r)
\gtrsim_\gamma
\frac1r e^{-r^2/8}.
\]
Moreover,
\[
\frac{1}{-\log\theta_\gamma(r)}
\lesssim_\gamma
r e^{r^2/8}.
\]
\end{lemma}

\begin{proof}
Let $a\coloneqq \log\gamma$, and $ x\coloneqq \frac r2+\frac ar$.
Since $\gamma\ge1$, we have $a\ge0$. Moreover, $x\ge r/2>0$, thus $x^{-1}\le \frac2r$. Hence, since $r\ge1$,
\[
x+x^{-1}
\le
\frac r2+\frac ar+\frac2r
\le
\left(\frac12+a+2\right)r
\lesssim_\gamma r.
\]
Using the definition of \(\theta_\gamma\) together with the Gaussian tail bound \(Q(x)\ge \phi(x)/(x+x^{-1})\), we obtain
\[
1-\theta_\gamma(r)
\ge
\gamma Q(x)
\ge
\frac{\gamma\phi(x)}{x+x^{-1}}
\gtrsim_\gamma
\frac{\gamma\phi(x)}{r}.
\]

Moreover,
\[
\gamma\phi(x)
=
\frac{\gamma}{\sqrt{2\pi}}e^{-x^2/2}
=
\frac{1}{\sqrt{2\pi}}
e^{\frac{-r^2}{8}+\frac{a}{2}-\frac{a^2}{(2r^2)}}
\ge
\frac{1}{\sqrt{2\pi}}
e^{\frac{a}{2}-\frac{a^2}{2}}e^{\frac{-r^2}{8}}
\gtrsim_\gamma e^{-r^2/8},
\]
where the inequality follows from $\tfrac{-a^2}{(2r^2)}\ge \tfrac{-a^2}{2}$.

Combining the above estimates yields $1-\theta_\gamma(r) \gtrsim_\gamma \frac1r e^{-r^2/8},$
as claimed. Finally, since $-\log z\ge1-z$ for every $z\in(0,1)$,
\[
\frac{1}{-\log\theta_\gamma(r)}
\le
\frac{1}{1-\theta_\gamma(r)}
\lesssim_\gamma
r e^{r^2/8}.
\]
\end{proof}

\section{Deferred proofs}
\label{app:deferred-proofs}
\textit{In this section, we collect the proofs deferred from the main text. The proofs are organized according to the corresponding sections and results in the paper.}

\subsection{Adaptive Gaussian Shifts}

\subsubsection{Pathwise Control of the Adaptive Shifts}
\label{app:proof-pathwise-interpolation}

\textit{In this section, we prove Lemma~\ref{lem:pathwise-interpolation} and establish the pathwise control of the adaptive shifts.}

\begin{lemma}[Restatement of Lemma~\ref{lem:pathwise-interpolation}]
\label{lem:pathwise-interpolation-app}
For the shifts constructed in Subsection~\ref{sec:constructing-shifts}, 
\begin{align*}
    \|X_t-\widetilde Y_t\| &\le r_t \qquad (t=0,\ldots,k),\\
    \|V_t\| &\le a_t \qquad (t=0,\ldots,k-1),
\end{align*}  
where \(a_t\coloneqq\bigl(\omega_{B_t}(r_t)-r_{t+1}\bigr)_+\). In particular, $\widetilde Y_k=X_k$.
\end{lemma}
\begin{proof}
The claim holds at $t=0$ because $r_0\ge\|x-y\|$. Suppose that $\|X_t-\widetilde Y_t\|\le r_t$. By the definition of $\omega_{B_t}$, $\|\Delta_t\|\le\omega_{B_t}(r_t)$. Since Euclidean projection onto a closed convex set is non-expansive,
$$\|X_{t+1}-\widetilde Y_{t+1}\|\le\|\Delta_t-V_t\|=\|\Delta_t\|\wedge r_{t+1}\le r_{t+1}.$$
Moreover,
$$\|V_t\|=(\|\Delta_t\|-r_{t+1})_+\le\big(\omega_{B_t}(r_t)-r_{t+1}\big)_+=a_t.$$
The result follows by induction. Since $r_k=0$, we obtain $\widetilde Y_k=X_k$.
\end{proof}

\subsubsection{Cost of Adaptive Gaussian Shifts}
\label{app:proof-adaptive-gaussian-shift}

\textit{In this section, we prove Lemma~\ref{lem:adaptive-gaussian-shift}, which quantifies the cost of adaptive Gaussian shifts.}

\begin{lemma}[Restatement of Lemma~\ref{lem:adaptive-gaussian-shift}]
Let $\mathbf P=\mathcal N(0,I_d)^{\otimes k}$ and let $\mathbf Q$ be the law of $\widetilde W=(\widetilde W_0,\ldots,\widetilde W_{k-1})$. Suppose that, under $\mathbf Q$, the conditional distribution of $\widetilde W_t$ given $\widetilde W_0,\ldots,\widetilde W_{t-1}$ is $\mathcal N(h_t,I_d)$, where $h_t$ is a measurable function of $\widetilde W_0,\ldots,\widetilde W_{t-1}$. If $\sum_{t=0}^{k-1}\|h_t\|^2\le A^2$ $\mathbf Q$-almost surely, then, for every $\gamma\ge1$,
$$\sE_\gamma(\mathbf Q\|\mathbf P)\le\theta_\gamma(A).$$
\end{lemma}

\begin{proof}
Let $S\coloneqq\sum_{t=0}^{k-1}\|h_t\|^2$. We first suppose that $S=A^2$ $\mathbf Q$-almost surely. Under $\mathbf P$, the conditional distribution of the $t$-th coordinate given the preceding coordinates is $\mathcal N(0,I_d)$, whereas under $\mathbf Q$ the conditional distribution of $\widetilde W_t$ given $\widetilde W_0,\ldots,\widetilde W_{t-1}$ is $\mathcal N(h_t,I_d)$. Hence $\mathbf Q\ll\mathbf P$, and the chain rule for conditional densities gives
$$L\coloneqq\log\frac{d\mathbf Q}{d\mathbf P}(\widetilde W)=\sum_{t=0}^{k-1}\Big(\langle h_t,\widetilde W_t\rangle-\frac12\|h_t\|^2\Big).$$
Define $G_t\coloneqq\widetilde W_t-h_t$. Conditional on $\widetilde W_0,\ldots,\widetilde W_{t-1}$, the random vector $G_t$ has distribution $\mathcal N(0,I_d)$. Therefore,
$$L=J+\frac12S,\qquad J\coloneqq\sum_{t=0}^{k-1}\langle h_t,G_t\rangle.$$
We now identify the distribution of $J$. For every $\lambda\in\mathbb R$, conditional on $\widetilde W_0,\ldots,\widetilde W_{t-1}$, we have $\langle h_t,G_t\rangle\sim\mathcal N(0,\|h_t\|^2)$, and hence
$$\mathbb E_{\mathbf Q}\Big[\exp\Big(i\lambda\langle h_t,G_t\rangle+\frac{\lambda^2}{2}\|h_t\|^2\Big)\,\Big|\,\widetilde W_0,\ldots,\widetilde W_{t-1}\Big]=1.$$
Applying this identity successively for $t=k-1,\ldots,0$ gives
$$\mathbb E_{\mathbf Q}\Big[\exp\Big(i\lambda J+\frac{\lambda^2}{2}S\Big)\Big]=1.$$
Since $S=A^2$ $\mathbf Q$-almost surely, $\mathbb E_{\mathbf Q}[e^{i\lambda J}]=e^{-\lambda^2A^2/2}$. Thus $J\sim\mathcal N(0,A^2)$, and consequently
$L\sim\mathcal N\Big(\frac{A^2}{2},A^2\Big).$

Since $L=\log(d\mathbf Q/d\mathbf P)(\widetilde W)$,
$$\sE_\gamma(\mathbf Q\|\mathbf P)=\mathbb E_{\mathbf Q}\big[(1-\gamma e^{-L})_+\big].$$
The distribution of $L$ is the log-likelihood-ratio distribution corresponding to a Gaussian shift of Euclidean norm $A$. Hence, we obtain from \eqref{eq:GaussianShift} that 
$ \sE_\gamma(\mathbf Q\|\mathbf P)=\theta_\gamma(A).$

Now suppose only that $S\le A^2$ $\mathbf Q$-almost surely. Let $e_1$ be the first standard basis vector in $\mathbb R^d$ and define $b\coloneqq\sqrt{(A^2-S)_+}$. Augment the path by one additional $\mathbb R^d$-valued coordinate. Let $\overline{\mathbf P}\coloneqq\mathbf P\otimes\mathcal N(0,I_d)$, and define $\overline{\mathbf Q}$ by first drawing $\widetilde W\sim\mathbf Q$ and then, conditionally on $\widetilde W$, drawing $\widetilde U\sim\mathcal N(be_1,I_d)$. Under $\overline{\mathbf Q}$,
$$\sum_{t=0}^{k-1}\|h_t\|^2+\|be_1\|^2=S+(A^2-S)=A^2$$
almost surely. Applying the preceding exact-shift argument to the augmented path gives $\sE_\gamma(\overline{\mathbf Q}\|\overline{\mathbf P})=\theta_\gamma(A)$. This, together with the data processing inequality, yields a bound on $\sE_\gamma(\mathbf Q\|\mathbf P)$. To do so, let $T:(\mathbb R^d)^{k+1}\to(\mathbb R^d)^k$ be the projection onto the first $k$ coordinates. Since $T_\#\overline{\mathbf Q}=\mathbf Q$ and $T_\#\overline{\mathbf P}=\mathbf P$, data processing gives
$$\sE_\gamma(\mathbf Q\|\mathbf P)\le\sE_\gamma(\overline{\mathbf Q}\|\overline{\mathbf P})=\theta_\gamma(A).$$
\end{proof}

\subsubsection{Radius-Schedule Bound}
\label{app:proof-radius-schedule}

\textit{In this section, we prove Theorem~\ref{thm:radius-schedule} by combining
the data-processing construction with the adaptive Gaussian shift bound.}

\begin{theorem}[Restatement of Theorem~\ref{thm:radius-schedule}]

\label{thm:radius-schedule-app}
Fix $x,y\in\mathcal K$ and a realized batch sequence
$\mathbf B=(B_0,\ldots,B_{k-1})$. Let $r_0,\ldots,r_k$ be deterministic
nonnegative numbers satisfying $r_0\ge\|x-y\|$ and $r_k=0$, and define
$a_t\coloneqq\big(\omega_{B_t}(r_t)-r_{t+1}\big)_+$. Then, for every
$\gamma\ge1$,
\[\sE_\gamma\left(\sK_{\mathbf B}^{k}(x,\cdot) \middle\|\sK_{\mathbf B}^{k}(y,\cdot) \right)\le\theta_\gamma\Big(\Big(\frac{1}{2\eta}\sum_{t=0}^{k-1}a_t^2\Big)^{1/2}\Big).\]
\end{theorem}

\begin{proof}
By \eqref{eq:DPIConstruction},
$\sE_\gamma\Big(\sK_{\mathbf B}^k(x,\cdot)\Big\|\sK_{\mathbf B}^k(y,\cdot)\Big)\le\sE_\gamma(\mathbf Q\|\mathbf P),$
where $\mathbf P=\Law(W)$ and $\mathbf Q=\Law(\widetilde W)$, with $\widetilde Z_t=Z_t+V_t/\sqrt{2\eta}$. It remains to verify the hypotheses of Lemma~\ref{lem:adaptive-gaussian-shift}.

By construction, $V_t$ is a measurable function of $Z_0,\ldots,Z_{t-1}$. Moreover,
$$\sigma(\widetilde Z_0,\ldots,\widetilde Z_{t-1})=\sigma(Z_0,\ldots,Z_{t-1}).$$
Indeed, each $\widetilde Z_s$ is a measurable function of $Z_0,\ldots,Z_s$, giving one inclusion. For the reverse inclusion, the variables $Z_s$ can be recovered successively from the shifted variables. The shift $V_0$ is deterministic, so $Z_0=\widetilde Z_0-V_0/\sqrt{2\eta}$. If $Z_0,\ldots,Z_{s-1}$ have already been recovered, then $V_s$ is determined by these variables and
$$Z_s=\widetilde Z_s-\frac{V_s}{\sqrt{2\eta}}.$$
Thus the two past sigma-fields coincide.

It follows that $V_t$ is measurable with respect to $\sigma(\widetilde Z_0,\ldots,\widetilde Z_{t-1})$. Since $Z_t$ is independent of $Z_0,\ldots,Z_{t-1}$ and has distribution $\mathcal N(0,I_d)$,
$$\widetilde Z_t\mid\widetilde Z_0,\ldots,\widetilde Z_{t-1}\sim\mathcal N\Big(\frac{V_t}{\sqrt{2\eta}},I_d\Big).$$
Therefore Lemma~\ref{lem:adaptive-gaussian-shift} applies with $h_t=V_t/\sqrt{2\eta}$. By Lemma~\ref{lem:pathwise-interpolation},
$$\sum_{t=0}^{k-1}\|h_t\|^2=\frac{1}{2\eta}\sum_{t=0}^{k-1}\|V_t\|^2\le\frac{1}{2\eta}\sum_{t=0}^{k-1}a_t^2.$$
Applying Lemma~\ref{lem:adaptive-gaussian-shift} with $A=\big(\frac{1}{2\eta}\sum_{t=0}^{k-1}a_t^2\big)^\frac{1}{2}$ and combining with the data-processing bound proves the result.
\end{proof}

\subsubsection{Optimal Shift Allocation}
\label{app:proof-optimal-shift}

\textit{In this section, we prove Proposition~\ref{prop:optimal-shift-allocation}, which characterizes the minimum total shift and the corresponding optimal allocation.}

\begin{proposition}[Restatement of Proposition~\ref{prop:optimal-shift-allocation}]
\label{prop:optimal-shift-allocation-app}
Among all sequences $\{r_t\}_{t=0}^k$  and $\{a_t\}_{t=0}^{k-1}$ satisfying $r_0=\|x-y\|$, $r_k=0$, and \eqref{eq:recursion}, the minimum of $\sum_{t=0}^{k-1}a_t^2$ is
$$\min\sum_{t=0}^{k-1}a_t^2=\frac{\|x-y\|^2}{S_k(c)},\qquad S_k(c)\coloneqq\sum_{j=1}^k c^{-2j}.$$
The minimizing sequences \(\{a_t^*\}_{t=0}^{k-1}\) and \(\{r_t^*\}_{t=0}^{k}\) are given by
$$a_t^*=\frac{\|x-y\|\,c^{-(t+1)}}{S_k(c)},\qquad r_t^*=\frac{\|x-y\|\,c^t}{S_k(c)}\sum_{j=t+1}^k c^{-2j}.$$
\end{proposition}

\begin{proof}
Dividing \eqref{eq:recursion} by $c^{t+1}$ gives $r_{t+1}/c^{t+1}=r_t/c^t-a_t/c^{t+1}$. Summing over $t=0,\ldots,k-1$ and using $r_0=\|x-y\|$ and $r_k=0$ yields
$$\sum_{t=0}^{k-1}\frac{a_t}{c^{t+1}}=\|x-y\|.$$
Cauchy--Schwarz therefore gives
$$\|x-y\|^2\le\Big(\sum_{t=0}^{k-1}a_t^2\Big)\Big(\sum_{t=0}^{k-1}c^{-2(t+1)}\Big)=S_k(c)\sum_{t=0}^{k-1}a_t^2.$$
Hence $\sum_{t=0}^{k-1}a_t^2\ge\|x-y\|^2/S_k(c)$. Equality holds when $a_t$ is proportional to $c^{-(t+1)}$, and the terminal constraint determines
$$a_t^*=\frac{\|x-y\|\,c^{-(t+1)}}{S_k(c)}.$$
For this choice,
$$\frac{r_t^*}{c^t}=\|x-y\|-\sum_{j=0}^{t-1}\frac{a_j^*}{c^{j+1}}=\frac{\|x-y\|}{S_k(c)}\sum_{j=t+1}^k c^{-2j}.$$
Thus $r_0^*=\|x-y\|$, $r_k^*=0$, and $r_t^*\ge0$. Moreover, the term $j=t+1$ in the final sum gives $a_t^*\le cr_t^*$, so the minimizing sequence is feasible.
\end{proof}

\subsubsection{Multi-Step \texorpdfstring{$\sE_\gamma$}{E-gamma} Contraction}
\label{app:proof-multistep-egamma}

\textit{In this section, we prove Theorem~\ref{thm:multistep-egamma} by combining
the optimal shift allocation with the radius-schedule bound.}

\begin{theorem}[Restatement of Theorem~\ref{thm:multistep-egamma}]
\label{thm:multistep-egamma-app}
Fix a realized batch sequence $\mathbf B=(B_0,\ldots,B_{k-1})$ and suppose that every map $\psi_{B_t}$ is $c$-Lipschitz. Then, for every $x,y\in\mathcal K$ and every $\gamma\ge1$,
$$\sE_\gamma\big(\sK_{\mathbf B}^k(x,\cdot)\big\|\sK_{\mathbf B}^k(y,\cdot)\big)\le\theta_\gamma\Big(\frac{\|x-y\|}{\sqrt{2\eta S_k(c)}}\Big).$$
Moreover,
$$\eta_\gamma\big(\sK_{\mathbf B}^k\big)\le\theta_\gamma\Big(\frac{D}{\sqrt{2\eta S_k(c)}}\Big),$$
where $D$ is the diameter of $\mathcal K$.
\end{theorem}

\begin{proof}
Proposition~\ref{prop:optimal-shift-allocation} provides a radius schedule for which Theorem~\ref{thm:radius-schedule} gives
$$\sE_\gamma\Big(\sK_{\mathbf B}^k(x,\cdot)\Big\|\sK_{\mathbf B}^k(y,\cdot)\Big)\le\theta_\gamma\Big(\frac{\|x-y\|}{\sqrt{2\eta S_k(c)}}\Big).$$
Taking the supremum over $x,y\in\mathcal K$, using $\|x-y\|\le D$, the monotonicity of $\theta_\gamma$, and the two-point characterization \eqref{eq:twoPoint} proves the second claim.
\end{proof}

\subsection{Mixing of Projected Langevin Monte Carlo}
\subsubsection{Non-Convex P-LMC Contraction}
\label{app:proof-plmc-nonconvex-contraction}

\textit{In this section, we prove Theorem~\ref{thm:plmc-nonconvex-contraction}, which establishes an $\mathsf E_\gamma$ contraction bound for P-LMC with $M$-smooth potentials and random batch sampling.}

\begin{theorem}[Restatement of Theorem~\ref{thm:plmc-nonconvex-contraction}]
    Assume that each $u_i$ is $M$-smooth, and let $c=1+\eta M$. Then, for every $k\ge1$ and $\gamma\ge1$,
$$\eta_\gamma(\sK^k)\le\theta_\gamma(\delta_k),\qquad \delta_k\coloneqq\sqrt{\frac{\Lambda}{1-c^{-2k}}}.$$
\end{theorem}

\begin{proof}
Fix a realized batch sequence $\mathbf B=(B_0,\ldots,B_{k-1})$. Since every $\psi_{B_t}$ is $c$-Lipschitz, Theorem~\ref{thm:multistep-egamma} gives
$$\sE_\gamma\big(\sK_{\mathbf B}^k(x,\cdot)\big\|\sK_{\mathbf B}^k(y,\cdot)\big)\le\theta_\gamma\Big(\frac{\|x-y\|}{\sqrt{2\eta S_k(c)}}\Big).$$
The unconditional transition laws are obtained by averaging over the same distribution of batch sequences. Joint convexity of $\mathsf E_\gamma$, followed by $\|x-y\|\le D$ and monotonicity of $\theta_\gamma$, therefore gives
$$\sE_\gamma\big(\sK^k(x,\cdot)\big\|\sK^k(y,\cdot)\big)\le\theta_\gamma\Big(\frac{D}{\sqrt{2\eta S_k(c)}}\Big).$$
Since $S_k(c)=(1-c^{-2k})/(c^2-1)$ and $c^2-1=2\eta(M+\eta M^2/2)$, we have
$$\frac{D}{\sqrt{2\eta S_k(c)}}=\sqrt{\frac{\Lambda}{1-c^{-2k}}}=\delta_k.$$
Taking the supremum over $x,y\in\mathcal K$ and using \eqref{eq:twoPoint} proves the result.
\end{proof}

\subsubsection{Non-Convex \texorpdfstring{$\sE_\gamma$}{E-gamma} Mixing}

\label{app:proof-nonconvex-egamma-mixing}

\begin{theorem}[Restatement of Theorem~\ref{thm:nonconvex-egamma-mixing}]
\label{thm:nonconvex-egamma-mixing-app}
Under the assumptions of Theorem~\ref{thm:plmc-nonconvex-contraction}, for every $\gamma\ge1$, $\varepsilon\in(0,1)$, and $\ell\ge1$,
$$T_{\mathrm{mix},\mathsf E_\gamma}(\varepsilon)\le\ell\Big\lceil\frac{\log(1/\varepsilon)}{-\log\theta_\gamma(\delta_\ell)}\Big\rceil.$$
Consequently,
$$T_{\mathrm{mix},\mathsf E_\gamma}(\varepsilon)\le\inf_{\ell\ge1}\ell\Big\lceil\frac{\log(1/\varepsilon)}{-\log\theta_\gamma\big(\sqrt{\Lambda/(1-c^{-2\ell})}\big)}\Big\rceil.$$
\end{theorem}

\begin{proof}
Fix $\ell\ge1$ and set $\rho_{\gamma,\ell}\coloneqq\theta_\gamma(\delta_\ell)$. By Theorem~\ref{thm:plmc-nonconvex-contraction}, $\eta_\gamma(\sK^\ell)\le\rho_{\gamma,\ell}$. Iterating the corresponding SDPI over $m$ blocks and using stationarity of $\pi^\eta$ gives, for every $x\in\mathcal K$,
$$\sE_\gamma\big(\sK^{m\ell}(x,\cdot)\big\|\pi^\eta\big)\le\rho_{\gamma,\ell}^m,\qquad \sE_\gamma\big(\pi^\eta\big\|\sK^{m\ell}(x,\cdot)\big)\le\rho_{\gamma,\ell}^m.$$ 
Choosing $m=\lceil\log(1/\varepsilon)/[-\log\rho_{\gamma,\ell}]\rceil$ proves the first claim. Optimizing over $\ell$ gives the second.
\end{proof}

\subsubsection{Explicit Non-Convex \texorpdfstring{$\sE_\gamma$}{E-gamma} Mixing Bound}
\label{app:proof-nonconvex-egamma-explicit}

\textit{In this section, we prove Corollary~\ref{cor:nonconvex-egamma-explicit},
which makes the dependence of the $\mathsf E_\gamma$ mixing time on the
non-convexity parameter $\Lambda$ explicit.}

\begin{corollary}[Restatement of Corollary~\ref{cor:nonconvex-egamma-explicit}]
\label{cor:nonconvex-egamma-explicit-app}
For every $\gamma\ge1$ and $\varepsilon\in(0,1)$,
$$T_{\mathrm{mix},\mathsf E_\gamma}(\varepsilon)\le\ell_\Lambda\Big\lceil\frac{\log(1/\varepsilon)}{-\log\theta_\gamma(\sqrt{1+\Lambda})}\Big\rceil.$$
Moreover,
$$T_{\mathrm{mix},\mathsf E_\gamma}(\varepsilon)\lesssim_{\gamma,c}\log\frac{e}{\varepsilon}\,\log(e+\Lambda)\,\sqrt{1+\Lambda}\,e^{\Lambda/8}.$$
In particular, for $\Lambda\ge2$,
$$T_{\mathrm{mix},\mathsf E_\gamma}(\varepsilon)\lesssim_{\gamma,c}\log\frac{e}{\varepsilon}\,\log\Lambda\,\sqrt{\Lambda}\,e^{\Lambda/8}.$$

\end{corollary}

\begin{proof}
The first claim follows from Theorem~\ref{thm:nonconvex-egamma-mixing} with $\ell=\ell_\Lambda$ and monotonicity of $\theta_\gamma$. By Lemma~\ref{lem:theta-gamma-tail-bound},
$$\frac{1}{-\log\theta_\gamma(\sqrt{1+\Lambda})}\lesssim_\gamma\sqrt{1+\Lambda}\,e^{(1+\Lambda)/8}\lesssim_\gamma\sqrt{1+\Lambda}\,e^{\Lambda/8}.$$
Moreover,
$\ell_\Lambda\le1+\frac{\log\sqrt{1+\Lambda}}{\log c}\lesssim_c\log(e+\Lambda).$
Using $\lceil z\rceil\le1+z$ and $\sqrt{1+\Lambda}e^{\Lambda/8}\ge1$ gives the second claim. For $\Lambda\ge2$, $\log(e+\Lambda)\asymp\log\Lambda$ and $\sqrt{1+\Lambda}\asymp\sqrt{\Lambda}$, which yields the final bound.
\end{proof}

\subsubsection{Gaussian Reduction}
\label{app:proof-gaussian-f-reduction}

\textit{We prove Proposition~\ref{prop:gaussian-f-reduction}, which shows that controlling the $\mathsf E_\gamma$ profile by that of a Gaussian mean shift yields the corresponding bound for general $f$-divergences.}

\begin{proposition}[Restatement of Proposition~\ref{prop:gaussian-f-reduction}]
Let $\mu,\nu$ be probability measures and suppose that, for some $r\ge0$,
$$\sE_\gamma(\mu\|\nu)\vee\sE_\gamma(\nu\|\mu)\le\theta_\gamma(r),\qquad \gamma\ge1.$$ If $f:(0,\infty)\to\mathbb R$ is twice continuously differentiable and $G_f(r)<\infty$, then
$$D_f(\mu\|\nu)\vee D_f(\nu\|\mu)\le G_f(r).$$
\end{proposition}

\begin{proof}
By the integral representation of $f$-divergences
\cite[Corollary~3.7]{cohen1998comparisons},
\begin{align}
\label{eq:f-representation}
D_f(\mu\|\nu)
=
\int_1^\infty
\left[
f''(\gamma)\sE_\gamma(\mu\|\nu)
+
\frac{1}{\gamma^3}
f''\left(\frac1\gamma\right)
\sE_\gamma(\nu\|\mu)
\right]
d\gamma.
\end{align}
Hence
$
D_f(\mu\|\nu)
\le
\int_1^\infty
\left[
f''(\gamma)
+
\frac{1}{\gamma^3}
f''\left(\frac1\gamma\right)
\right]
\theta_\gamma(r)\,d\gamma$.
By symmetry of the equal-variance Gaussian location family,
\[
\sE_\gamma\big(\mathcal N(r,1)\big\|\mathcal N(0,1)\big)
=
\sE_\gamma\big(\mathcal N(0,1)\big\|\mathcal N(r,1)\big)
=
\theta_\gamma(r).
\]
Applying \eqref{eq:f-representation} to these Gaussian measures shows
that the integral above equals $G_f(r)$. Interchanging $\mu$ and $\nu$
gives the reverse bound.
\end{proof}

\subsubsection{Non-Convex \texorpdfstring{$f$}{f}-Divergence Mixing}
\label{app:proof-nonconvex-f-mixing}

\textit{We prove Theorem~\ref{thm:nonconvex-f-mixing}, which shows how the blockwise $\mathsf E_\gamma$ contraction yields geometric contraction in general $f$-divergences and the corresponding non-convex mixing-time bound.}

\begin{theorem}[Restatement of Theorem~\ref{thm:nonconvex-f-mixing}]
\label{thm:nonconvex-f-mixing-app}
Let $f$ satisfy the assumptions of Proposition~\ref{prop:gaussian-f-reduction}. For $k\ge\ell_\Lambda$, let $m=\lfloor k/\ell_\Lambda\rfloor$. Then, for any initial distribution $\mu_0$, with $\mu_k=\mu_0\sK^k$,
$$D_f(\mu_k\|\pi^\eta)\vee D_f(\pi^\eta\|\mu_k)\le G_f(\sqrt{1+\Lambda})\big(\theta_1(\sqrt{1+\Lambda})\big)^{m-1}.$$
Consequently,
$$T_{\mathrm{mix},D_f}(\varepsilon)\le\ell_\Lambda\Bigg[1+\Bigg\lceil\frac{\log_+\big(G_f(\sqrt{1+\Lambda})/\varepsilon\big)}{-\log\theta_1(\sqrt{1+\Lambda})}\Bigg\rceil\Bigg].$$
If $c$ is fixed and $\Lambda\ge2$, then
$$T_{\mathrm{mix},D_f}(\varepsilon)\lesssim_c\log\Lambda\,\sqrt{\Lambda}\,e^{\Lambda/8}\log\Big(e+\frac{G_f(\sqrt{1+\Lambda})}{\varepsilon}\Big).$$
\end{theorem}

\begin{proof}
By stationarity of $\pi^\eta$, joint convexity of $f$-divergence, and
Proposition~\ref{prop:gaussian-f-reduction},
\[
D_f(\mu_0\sK^{\ell_\Lambda}\|\pi^\eta)
\vee
D_f(\pi^\eta\|\mu_0\sK^{\ell_\Lambda})
\le
G_f(\sqrt{1+\Lambda}).
\]
Moreover,
$
\eta_\gamma(\sK^{\ell_\Lambda})
\le
\theta_\gamma(\sqrt{1+\Lambda})
\le
\theta_1(\sqrt{1+\Lambda})$.
Using the integral representation \eqref{eq:f-representation}, each
additional block therefore contracts both $f$-divergences by at most
$\theta_1(\sqrt{1+\Lambda})$. Hence, after $m$ complete blocks,
\[
D_f(\mu_0\sK^{m\ell_\Lambda}\|\pi^\eta)
\vee
D_f(\pi^\eta\|\mu_0\sK^{m\ell_\Lambda})
\le
G_f(\sqrt{1+\Lambda})(\theta_1(\sqrt{1+\Lambda}))^{m-1}.
\]
Any remaining iterations can only decrease the divergences by data processing. Solving
$$G_f(\sqrt{1+\Lambda})(\theta_1(\sqrt{1+\Lambda}))^{m-1}\le\varepsilon$$ gives the stated finite-parameter bound. Finally,
$\ell_\Lambda\lesssim_c\log\Lambda$ and
$(-\log\theta_1(\sqrt{1+\Lambda}))^{-1}
\lesssim
\sqrt{\Lambda}\,e^{\Lambda/8}
$
for fixed $c>1$ and $\Lambda\ge2$, which gives the explicit estimate.
\end{proof}

\subsubsection{KL, \texorpdfstring{$\chi^2$}{chi-square}, and R\'enyi Mixing}
\label{app:proof-nonconvex-specific-divergences}

\textit{We prove Corollary~\ref{cor:nonconvex-specific-divergences}, which specializes the general $f$-divergence mixing bound to KL, $\chi^2$, and R\'enyi divergences by evaluating the corresponding Gaussian-shift profiles.}

\begin{corollary}[Restatement of Corollary~\ref{cor:nonconvex-specific-divergences}]
\label{cor:nonconvex-specific-divergences-app}
Suppose $\Lambda\ge2$. For every $\varepsilon>0$, we have
$$T_{\mathrm{mix},\mathsf{KL}}(\varepsilon)\lesssim_c\log\Lambda\,\sqrt{\Lambda}\,e^{\Lambda/8}\Big(\log\Lambda+\log\big(e+1/\varepsilon\big)\Big),$$
and
$$T_{\mathrm{mix},\chi^2}(\varepsilon)\lesssim_c\log\Lambda\,\sqrt{\Lambda}\,e^{\Lambda/8}\Big(\Lambda+\log\big(e+1/\varepsilon\big)\Big).$$
Moreover, for R\'enyi divergence $D_\alpha$ with $\alpha>1$,
$$T_{\mathrm{mix},D_\alpha}(\varepsilon)\lesssim_c\log\Lambda\,\sqrt{\Lambda}\,e^{\Lambda/8}\Big(\alpha^2\Lambda+\log\big(e+1/\varepsilon\big)\Big).$$
\end{corollary}

\begin{proof}
Set $R\coloneqq\sqrt{1+\Lambda}$. By Theorem~\ref{thm:nonconvex-f-mixing}, for any $f$ satisfying the assumptions of Proposition~\ref{prop:gaussian-f-reduction},
$$T_{\mathrm{mix},D_f}(\varepsilon)\lesssim_c\log\Lambda\,\sqrt{\Lambda}\,e^{\Lambda/8}\log\Big(e+\frac{G_f(R)}{\varepsilon}\Big).$$

For KL divergence, the Gaussian profile is
$G_{\mathsf{KL}}(R)=D_{\mathsf{KL}}\big(\mathcal N(R,1)\big\|\mathcal N(0,1)\big)=\frac{R^2}{2}=\frac{1+\Lambda}{2}.$
Since $\Lambda\ge2$,
$$\log\Big(e+\frac{G_{\mathsf{KL}}(R)}{\varepsilon}\Big)\lesssim\log\Lambda+\log\big(e+1/\varepsilon\big),$$
which gives the first claim.

For $\chi^2$-divergence,
$G_{\chi^2}(R)=\chi^2\big(\mathcal N(R,1)\big\|\mathcal N(0,1)\big)=e^{R^2}-1=e^{1+\Lambda}-1.$ Hence
$$\log\Big(e+\frac{G_{\chi^2}(R)}{\varepsilon}\Big)\le R^2+\log\big(e+1/\varepsilon\big)\lesssim\Lambda+\log\big(e+1/\varepsilon\big),$$
which proves the second claim.

For R\'enyi divergence of order $\alpha>1$, define
$H_\alpha(\mu\|\nu)\coloneqq e^{(\alpha-1)D_\alpha(\mu\|\nu)}-1.$
This is the $f$-divergence generated by $f_\alpha(t)=t^\alpha-1$. Moreover,
$D_\alpha\big(\mathcal N(R,1)\big\|\mathcal N(0,1)\big)=\frac{\alpha R^2}{2},$
and therefore
$G_{H_\alpha}(R)=e^{\alpha(\alpha-1)R^2/2}-1.$
Since $D_\alpha(\mu\|\nu)\le\varepsilon$ if and only if $H_\alpha(\mu\|\nu)\le e^{(\alpha-1)\varepsilon}-1$, Theorem~\ref{thm:nonconvex-f-mixing} applied to $H_\alpha$ gives
$$T_{\mathrm{mix},D_\alpha}(\varepsilon)\lesssim_c\log\Lambda\,\sqrt{\Lambda}\,e^{\Lambda/8}\log\Bigg(e+\frac{e^{\alpha(\alpha-1)R^2/2}-1}{e^{(\alpha-1)\varepsilon}-1}\Bigg).$$
Let $A\coloneqq\alpha(\alpha-1)R^2/2$ and $B\coloneqq(\alpha-1)\varepsilon$. Using $e^A-1\le Ae^A$ and $e^B-1\ge B$ gives
$\frac{e^A-1}{e^B-1}\le\frac{\alpha R^2}{2\varepsilon}e^A.$
Consequently,
$$\log\Big(e+\frac{e^A-1}{e^B-1}\Big)\le A+\log\Big(e+\frac{\alpha R^2}{2\varepsilon}\Big)\lesssim\alpha^2\Lambda+\log\big(e+1/\varepsilon\big),$$
where we used $R^2=1+\Lambda\lesssim\Lambda$ and $\alpha>1$. Substituting this estimate above proves the R\'enyi bound.
\end{proof}

\subsection{Lower Bound}

\subsubsection{Crossing Probability for the Concave Quadratic Example}
\label{app:concave-crossing}

\textit{In this section, we bound the probability that the one-dimensional
P-LMC chain used in Section~\ref{sec:lower-bound} crosses from the right
half of the interval to the left.}

\begin{lemma}[Crossing probability]
\label{lem:concave-crossing}
Consider the chain
\[
X_{t+1}
=
\Pi_{[-R,R]}
\left(cX_t+\sqrt{2\eta}\,Z_t\right),
\qquad
Z_t\overset{\mathrm{iid}}{\sim}\mathcal N(0,1),
\]
initialized at $X_0=R$, where $c=1+\eta M>1$. Let $\tau_0\coloneqq\inf\{t\ge1:X_t\le0\}$.
Then, for every integer $k\ge1$,
\[
\mathbb P_R(\tau_0\le k)
\le
2kQ\left(\frac{\sqrt{\Lambda}}{2}\right).
\]
\end{lemma}

\begin{proof}
Consider one excursion away from the right endpoint $R$. Until the process
either returns to $R$ or reaches the non-positive half-line, projection does
not affect the recursion. We may therefore compare the excursion with the
unprojected process
\[
Y_{j+1}=cY_j+\sqrt{2\eta}\,Z_j,
\qquad
Y_0=R.
\]

After rescaling, $c^{-j}Y_j
=
R+\sqrt{2\eta}\sum_{i=0}^{j-1}c^{-(i+1)}Z_i$.
The random sum on the right is a centered Gaussian martingale. Its total
quadratic variation over an infinite time horizon is
\[
v_\infty
=
2\eta\sum_{i=0}^\infty c^{-2(i+1)}
=
\frac{2\eta}{c^2-1}.
\]
Thus the probability that this excursion ever reaches the non-positive
half-line is bounded by the probability that a Brownian motion with time
horizon $v_\infty$ crosses the level $-R$. By the reflection principle,
this probability is at most
\[
2Q\left(\frac{R}{\sqrt{v_\infty}}\right)
=
2Q\left(\frac{\sqrt{\Lambda}}{2}\right),
\]
where the last equality follows from $R=D/2$ and the definition of
$\Lambda$.

By time $k$, the chain can make at most $k$ excursions from $R$. Applying
the strong Markov property at successive returns to $R$ and taking a union
bound proves the claim.
\end{proof}

\subsubsection{Concave Quadratic Mixing Lower Bound}
\label{app:proof-concave-egamma-lower}

\textit{In this section, we prove Proposition~\ref{prop:concave-egamma-lower} using the crossing estimate of Lemma~\ref{lem:concave-crossing}.}

\begin{proposition}[Restatement of Proposition~\ref{prop:concave-egamma-lower}]
\label{prop:concave-egamma-lower-app}
For every $\gamma\ge1$ and $k\ge1$,
$$\sE_\gamma\big(\pi^\eta\big\|\sK^k(R,\cdot)\big)\ge\frac12-2\gamma kQ\Big(\frac{\sqrt{\Lambda}}{2}\Big).$$
Consequently, for every $\varepsilon\in(0,1/2)$,
$$T_{\mathrm{mix},\mathsf E_\gamma}(\varepsilon)\gtrsim\frac{1-2\varepsilon}{\gamma}\sqrt{\Lambda}\,e^{\Lambda/8}.$$
\end{proposition}

\begin{proof}
Let $A=[-R,0]$. By Lemma~\ref{lem:concave-crossing},
$\sK^k(R,A)\le2kQ\Big(\frac{\sqrt{\Lambda}}{2}\Big).$
Since $\pi^\eta(A)=1/2$, the definition of $\mathsf E_\gamma$-divergence in \eqref{eq:defE_gamma} gives
$$\sE_\gamma\big(\pi^\eta\big\|\sK^k(R,\cdot)\big)\ge\pi^\eta(A)-\gamma\sK^k(R,A)\ge\frac12-2\gamma kQ\Big(\frac{\sqrt{\Lambda}}{2}\Big).$$
Thus, the divergence remains larger than $\varepsilon$ whenever
$k<\frac{1/2-\varepsilon}{2\gamma Q(\sqrt{\Lambda}/2)}.$
Since $T_{\mathrm{mix},\mathsf E_\gamma}(\varepsilon)$ requires both directional divergences to be at most $\varepsilon$ uniformly over the initial state,
$$T_{\mathrm{mix},\mathsf E_\gamma}(\varepsilon)\ge\frac{1/2-\varepsilon}{2\gamma Q(\sqrt{\Lambda}/2)}.$$
Finally, the Gaussian tail bound $Q(t)\le\phi(t)/t$ gives
$\frac{1}{Q(\sqrt{\Lambda}/2)}\gtrsim\sqrt{\Lambda}\,e^{\Lambda/8},$
which proves the result.
\end{proof}

\subsection{Extensions}

\subsubsection{Batch-Dependent Contraction Bound}
\label{app:proof-random-batch-extension}

\textit{In this section, we prove Proposition~\ref{prop:random-batch-extension}. The argument generalizes the optimal-shift calculation to realized batch-dependent Lipschitz constants.}

\begin{proposition}[Restatement of Proposition~\ref{prop:random-batch-extension}]
\label{prop:random-batch-extension-app}
For a realized batch sequence $\mathbf B=(B_0,\ldots,B_{k-1})$, define
$$S_k(\mathbf B)\coloneqq\sum_{t=0}^{k-1}\prod_{j=0}^t c_{B_j}^{-2}.$$
Then, for every $x,y\in\mathcal K$ and $\gamma\ge1$,
$$\sE_\gamma\big(\sK_{\mathbf B}^k(x,\cdot)\big\|\sK_{\mathbf B}^k(y,\cdot)\big)\le\theta_\gamma\Big(\frac{\|x-y\|}{\sqrt{2\eta S_k(\mathbf B)}}\Big).$$
Consequently,
$$\sE_\gamma\big(\sK^k(x,\cdot)\big\|\sK^k(y,\cdot)\big)\le\mathbb E_{\mathbf B}\Big[\theta_\gamma\Big(\frac{\|x-y\|}{\sqrt{2\eta S_k(\mathbf B)}}\Big)\Big].$$
\end{proposition}

\begin{proof}
Fix $\mathbf B$, write $c_t\coloneqq c_{B_t}$, and let $p_t\coloneqq\prod_{j=0}^t c_j$, with $p_{-1}\coloneqq1$. For a radius schedule satisfying $r_{t+1}=c_tr_t-a_t$, $r_0=\|x-y\|$, and $r_k=0$, division by $p_t$ and telescoping give
$$\sum_{t=0}^{k-1}\frac{a_t}{p_t}=\|x-y\|.$$
Hence Cauchy--Schwarz yields
$$\sum_{t=0}^{k-1}a_t^2\ge\frac{\|x-y\|^2}{\sum_{t=0}^{k-1}p_t^{-2}}=\frac{\|x-y\|^2}{S_k(\mathbf B)}.$$
Equality is attained by $a_t^*=\|x-y\|p_t^{-1}/S_k(\mathbf B)$. The corresponding radii are
$r_t^*=\frac{\|x-y\|p_{t-1}}{S_k(\mathbf B)}\sum_{s=t}^{k-1}p_s^{-2},$
which satisfy $r_0^*=\|x-y\|$, $r_k^*=0$, and $a_t^*\le c_tr_t^*$. Since $\omega_{B_t}(r)\le c_tr$, Theorem~\ref{thm:radius-schedule} gives the first claim. The unconditional transition laws are mixtures over the same distribution of batch sequences, so the second follows from the joint convexity of $\mathsf E_\gamma$.
\end{proof}

\subsubsection{Geometric Mixing from Average Batch Contraction}
\label{app:proof-average-batch-contraction}

\textit{In this section, we prove Corollary~\ref{cor:average-batch-contraction}, showing that average contraction of the random batch maps is sufficient for geometric mixing.}

\begin{corollary}[Restatement of Corollary~\ref{cor:average-batch-contraction}]
\label{cor:average-batch-contraction-app}
Suppose that $\rho_p<1$ for some $p\in(0,1]$. Then, for every $k\ge1$,
$$\eta_1(\sK^k)\le\Big(\frac{D}{\sqrt{4\pi\eta}}\Big)^p\rho_p^k.$$
Consequently, for every $\varepsilon\in(0,1)$,
$$T_{\mathrm{mix},\mathsf{TV}}(\varepsilon)\lesssim\frac{1}{1-\rho_p}\log\Big(e+\frac{(D/\sqrt{\eta})^p}{\varepsilon}\Big).$$
\end{corollary}

\begin{proof}
Since $\theta_1(r) = 1 - 2Q(r/2)$,
$$\theta_1(r)\le\min\Big\{1,\frac{r}{\sqrt{2\pi}}\Big\}\le\Big(\frac{r}{\sqrt{2\pi}}\Big)^p.$$
Moreover, the last term in $S_k(\mathbf B)$ gives
$S_k(\mathbf B)\ge\prod_{j=0}^{k-1}c_{B_j}^{-2}.$
Applying Proposition~\ref{prop:random-batch-extension} with $\gamma=1$ and $\|x-y\|\le D$ therefore gives
$$\TV\big(\sK^k(x,\cdot),\sK^k(y,\cdot)\big)\le\Big(\frac{D}{\sqrt{4\pi\eta}}\Big)^p\mathbb E\Big[\prod_{j=0}^{k-1}c_{B_j}^p\Big].$$
Since the batches are i.i.d., the expectation on the right equals $\rho_p^k$. Taking the supremum over $x,y$ proves the first claim. Averaging one argument with respect to $\pi^\eta$ yields
$$\sup_{x\in\mathcal K}\TV\big(\sK^k(x,\cdot),\pi^\eta\big)\le\Big(\frac{D}{\sqrt{4\pi\eta}}\Big)^p\rho_p^k,$$
and solving for $k$, together with $-\log\rho_p\ge1-\rho_p$, gives the stated mixing-time bound.
\end{proof}

\subsubsection{Strongly Convex Potentials}
\label{app:proof-strongly-convex-extension}

\textit{In this section, we prove Corollary~\ref{cor:strongly-convex-extension}
and derive the resulting TV mixing-time bounds.}
\begin{corollary}[Restatement of Corollary~\ref{cor:strongly-convex-extension}]
\label{cor:strongly-convex-extension-app}
Suppose each $u_i$ is $m$-strongly convex and $M$-smooth, $0<\eta\le2/(m+M)$, and $q=1-\eta m$. Then, for every $x,y\in\mathcal K$, $k\ge1$, and $\gamma\ge1$,
$$\sE_\gamma\big(\sK^k(x,\cdot)\big\|\sK^k(y,\cdot)\big)\le\theta_\gamma\Big(\|x-y\|q^k\sqrt{\frac{1-q^2}{2\eta(1-q^{2k})}}\Big).$$
Moreover, for every $\varepsilon\in(0,1)$,
\begin{align*}
T_{\mathrm{mix},\mathsf{TV}}(\varepsilon)
&\lesssim\frac{1}{1-q}\log\Big(e+\frac{D}{\varepsilon}\sqrt{\frac{1-q^2}{\eta}}\Big) \lesssim\frac{1}{\eta m}\log\Big(e+\frac{D\sqrt m}{\varepsilon}\Big).
\end{align*}
\end{corollary}

\begin{proof}
The case $q=0$ is immediate, so assume $q\in(0,1)$. By Lemma~\ref{lem:batch-map-lipschitz}, every batch gradient map $\psi_B$ is $q$-contractive. Thus, for any realized batch sequence $\mathbf B$, applying Theorem~\ref{thm:multistep-egamma} with $c=q$ and substituting the expression for $S_k(q)$ gives the stated $\mathsf E_\gamma$-divergence bound for $\sK_{\mathbf B}^k$. Since this bound is uniform over $\mathbf B$, averaging over the batches and using the joint convexity of $\mathsf E_\gamma$ yields the same bound for $\sK^k$.
For $\gamma=1$, $\theta_1(r)\le r/\sqrt{2\pi}$. Once $q^{2k}\le1/2$, we therefore have
$$\sup_{x,y\in\mathcal K}\TV\big(\sK^k(x,\cdot),\sK^k(y,\cdot)\big)\lesssim Dq^k\sqrt{\frac{1-q^2}{\eta}}.$$
Averaging one argument with respect to $\pi^\eta$ gives the same bound for $\sup_x\TV(\sK^k(x,\cdot),\pi^\eta)$. Solving for $k$ yields the first mixing estimate. Finally, $1-q=\eta m$, $-\log q\ge1-q$, and $(1-q^2)/\eta=m(1+q)\le2m$, which gives the second.
\end{proof}

\section{Contractivity of gradient maps}
\label{app:batch-map-lipschitz}

\textit{In this section, we recall standard Lipschitz bounds for the gradient update map under smoothness, convexity, and strong convexity.}

\begin{lemma}
\label{lem:batch-map-lipschitz}
Let $B\subseteq[n]$ be nonempty and define
\[
u_B(x)\coloneqq \frac{1}{|B|}\sum_{i\in B}u_i(x),
\qquad
\psi_B(x)\coloneqq x-\eta\nabla u_B(x).
\]
Suppose that each $u_i$ is $M$-smooth. Then $\psi_B$ is $c$-Lipschitz,
where one may take
\[
c=
\begin{cases}
1+\eta M,
& \text{under smoothness alone},\\[1mm]
1,
& \text{if each $u_i$ is convex and }\eta\le 2/M,\\[1mm]
1-\eta m,
& \text{if each $u_i$ is $m$-strongly convex and }
\eta\le 2/(m+M).
\end{cases}
\]
These are standard Lipschitz properties of gradient updates; see
\cite[Lemma~3.6]{hardt2016train} for the smooth and convex cases and
\cite[Lemma~2.2]{altschuler2022resolving} for the strongly convex bound.
They apply to $u_B$ since averaging preserves smoothness, convexity,
and strong convexity.
\end{lemma}

\end{document}